\ifdefined\pdfminorversion\pdfminorversion=7\relax\fi
\documentclass[sigconf,nonacm]{acmart}
\setcopyright{none}
\begin{document}
\title[Passive-Action Residual Flow Matching for LOB Simulation]{Passive-Action Residual Flow Matching for Agent-Responsive Limit Order Book Simulation}
\author{Ximan Sun}
\affiliation{%
  \institution{Duke University}
  \city{Durham}
  \state{NC}
  \country{USA}}
\email{ximan.sun@duke.edu}
\orcid{0009-0004-3254-9935}

\author{Yanhui Ren}
\affiliation{%
  \institution{The University of North Carolina at Chapel Hill}
  \city{Chapel Hill}
  \state{NC}
  \country{USA}}
\email{yar@ad.unc.edu}

\author{Zhipeng Cao}
\affiliation{%
  \institution{Duke University}
  \city{Durham}
 \state{NC}
  \country{USA}}
\email{zhipeng.cao@duke.edu}
\begin{abstract}
A limit order book simulator may need to support new order sizes after its
no-action dynamics have been calibrated. We introduce Passive-Action Residual
Flow Matching (PAR-FM), which generates a stochastic no-action trajectory
and an action-dependent deviation from the same market history and initial
noise. An action gate allows the response model to be updated while the
passive generator stays fixed. In ABIDES, we adapt pretrained models to four
previously unseen market-order sizes and evaluate their responses against paired
simulator outcomes. With 128 adaptation contexts, updating only the PAR-FM
adapter gives a normalized new-action mean absolute error of 0.4788 and zero
no-action drift. Fully updating a joint conditional flow model gives a lower
error of 0.4707 and a drift of 0.3236. Across three adaptation budgets,
PAR-FM reduces its own pre-adaptation error by 10.7--13.7\%. In a separate
ABIDES label-fraction study, the joint model has lower error at 1--25\%
supervision. On LOBench-derived snapshots and FI-2010, we evaluate passive
fidelity and train action responses using prescribed behavioral constraints.
These public-data diagnostics measure how the model behaves under those
constraints. The paired ABIDES experiments quantify response accuracy
within the specified simulator.
\end{abstract}
\maketitle

\section{Introduction}

Consider a limit order book (LOB) simulator calibrated for market buys and sells
of 200 shares. An experimenter wants to add 400- and 600-share orders while
preserving the no-action trajectories used in earlier experiments. Here
``no action'' means that the experimenter submits no additional order.
Background market activity continues. Extending the simulator raises two
measurable questions. How accurately does it predict the response to each
new size? When given the same history and random seed as before the update,
how much does its no-action trajectory change?

\paragraph{Scenario control and order interventions.}
FlowLOB~\cite{wangFlowLOB2026} conditions a flow-matching generator on
properties of a future book, such as volatility, liquidity, trend, and
order-book imbalance. For example, it requests a high-volatility scenario
and tests whether the volatility of the generated books moves toward the
upper tail observed in historical data. Our control variable is the signed
size of an external order. For a given history and market regime, we vary
that order while sharing the initial noise across rollouts. In ABIDES we
can branch the simulator from a common state with the same background
realization, observe the effect of the order, and score the predicted
difference. This tests a different capability from steering a market
statistic or transferring a generator to an unseen instrument.

\paragraph{Model and adaptation.}
Passive-Action Residual Flow Matching (PAR-FM) models a stochastic passive
continuation and adds an action-dependent residual. A zero action closes
the gate on the residual. With the passive computation and output processing
fixed, updating only the adapter therefore preserves each no-action rollout
for the same context and noise. Table~\ref{tab:action-adaptation} measures
what this design costs in response accuracy. Starting from models trained
on signed sizes $-200,0,+200$, we fit the four new sizes $\pm400$ and
$\pm600$ in ABIDES. At the largest adaptation budget, PAR-FM's new-action
error exceeds that of a fully updated joint conditional flow model by
0.0081 (paired 95\% bootstrap interval $[0.0050,0.0116]$).
The joint update changes its no-action trajectories by 0.3236 on average
in normalized units. PAR-FM's drift is zero at all three budgets.

\begin{table}[!ht]
\centering
\caption{Adapting to unseen market-order sizes in ABIDES. Each row gives
the number of training contexts used for adaptation. All rows use the same
200 held-out evaluation contexts. New-action effect MAE is the mean
$\pm$ sample SD over five seeds. Drift is the mean absolute change in
normalized no-action rollouts from each model's own checkpoint.}
\label{tab:action-adaptation}
\small
\setlength{\tabcolsep}{3pt}
\begin{tabular}{@{}rccrr@{}}
\toprule
 & \multicolumn{2}{c}{New-action MAE} & \multicolumn{2}{c}{No-action drift} \\
\cmidrule(lr){2-3}\cmidrule(l){4-5}
Contexts & PAR adapter & Joint full & PAR & Joint \\
\midrule
8   & $0.4954\pm0.0097$ & $0.4728\pm0.0037$ & 0 & 0.3757 \\
32  & $0.4800\pm0.0040$ & $0.4717\pm0.0026$ & 0 & 0.4126 \\
128 & $0.4788\pm0.0023$ & $0.4707\pm0.0043$ & 0 & 0.3236 \\
\bottomrule
\end{tabular}
\end{table}

\begin{figure*}[t]
  \centering
  \includegraphics[width=\textwidth]{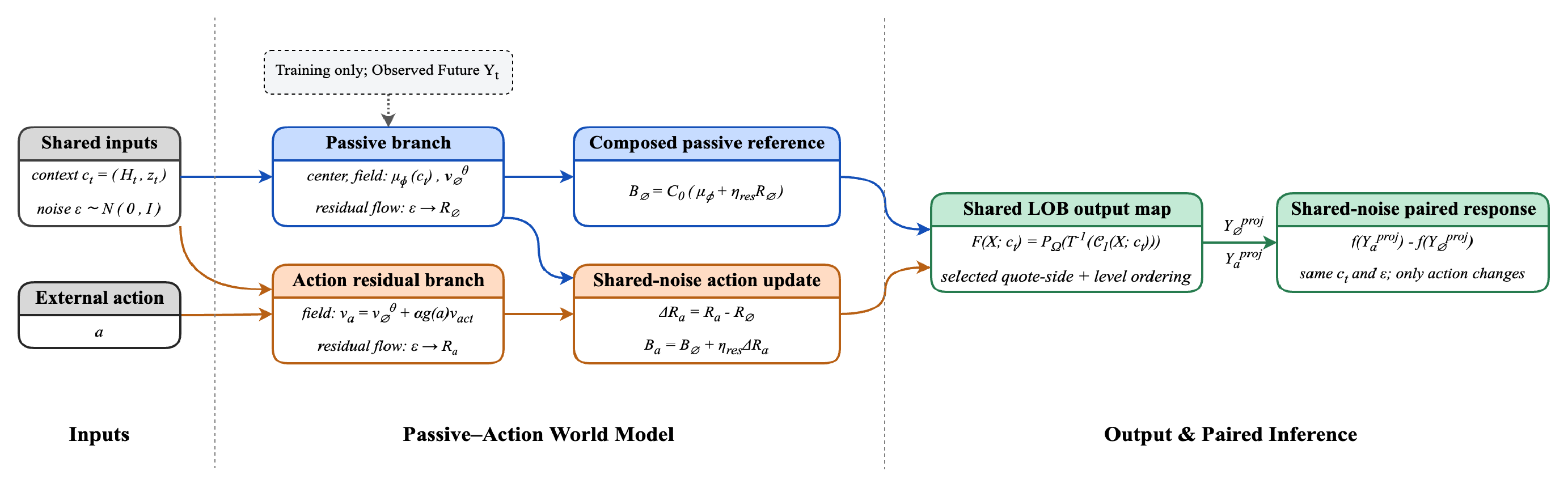}
  \caption{Overview of PAR-FM. Shared context and noise drive passive and
  action-conditioned residual flows. $\mathcal C_0$ forms the passive reference,
  and their shared-noise endpoint difference modifies only the action path.
  Both paths share the output map
  $\mathcal C_1\!\rightarrow T^{-1}\!\rightarrow P_\Omega$; their projected
  single-noise difference defines the paired estimator. The observed $Y_t$ is used only for
  passive supervision.}
  \Description{Flow diagram. Shared history, regime, and initial noise enter
  passive and action residual branches; the external action enters only the
  action branch. A training-only observed future supervises the passive branch.
  The passive center and residual endpoint form a passive reference; the
  shared-noise endpoint difference modifies only its action copy. A shared
  structural transformation, inverse transform, and selected projection
  produce paired no-action and action futures whose metric difference is the
  single-noise paired estimator.}
  \label{fig:parfm-overview}
\end{figure*}

Figure~\ref{fig:parfm-overview} shows how the two rollouts share a passive
reference and output map.

\paragraph{Evidence from public books.}
Historical LOB data provide one realized future for each observed history.
We use LOBench-derived snapshots and FI-2010 to evaluate passive forecasts
and to test whether generated responses obey the direction and size ordering
specified during training. Structured output processing enforces selected
price constraints, including level ordering. These checks describe the
behavior of the fitted simulator. Identifying the causal effect of an order
in the real market would require additional evidence. We use a matched
paired-versus-direct composition experiment to study response variability
and use ABIDES branches for accuracy comparisons with known interventions.
Appendix~\ref{app:cross-domain-portability} also tests the same interface
in separately trained traffic and visual-dynamics models.
Code, configurations, and selected results are archived with the paper.\footnote{\url{https://anonymous.4open.science/r/Agent-Responsive-Flow-Matching-for-Controllable-Limit-Order-Book-Simulation-3270/}}

\section{Related Work}
\label{sec:related-work}

\subsection{Interactive and data-driven LOB simulation}

Historical replay evaluates an agent against a fixed observed trajectory, but
the replayed market cannot respond to the agent. Agent-based simulators such as
ABIDES instead support order injection, fills, and endogenous response through
interacting background agents and an exchange
\cite{balchHowEvaluateTrading2019,byrdABIDESHighFidelityMultiAgent2020}. Their
behavior, however, depends on the specification and calibration of the agent
population.

Data-driven simulators learn market behavior from historical observations.
The World Agent line of work studies conditional LOB generation, robustness,
and responsiveness
\cite{colettaTowardsRealisticMarket2021,colettaLearningSimulateRealistic2022,colettaConditionalGeneratorsLimit2023}.
TRADES uses a Transformer diffusion model to generate order flow and evaluates
its response to an experimental agent, while MarS develops an order-level
foundation model for realistic, interactive, and controllable simulation
\cite{bertiTRADESGeneratingRealistic2025a,liMarSFinancialMarket2025}.
Queue-reactive models provide another route to self-impact and post-trade
feedback \cite{huangSimulatingAnalyzingOrder2015,nobleBridgingRealityGap2026}. These studies establish
interactive market simulation; PAR-FM addresses the distinct representation
question of whether passive uncertainty and action-induced change should be
modeled jointly or as paired residual components.

\subsection{Controllable and structured LOB generation}

Deep LOB generators operate on either order messages or state trajectories.
Autoregressive message models can update the book through matching or
reconstruction engines
\cite{liGeneratingRealisticStock2020,nagyGenerativeAIEndtoEnd2023}, whereas
diffusion models generate complete trajectories in parallel. Painting the
Market represents LOB states as structured images and
uses diffusion inpainting to generate future books
\cite{backhousePaintingMarketGenerative2025}; TRADES instead generates
conditional order flow.

Controllable models also vary what is held fixed across alternative futures.
DiffLOB conditions generation on hypothetical market regimes such as trend,
volatility, liquidity, and imbalance
\cite{wangDiffLOBDiffusionModels2026}. PAR-FM holds the observed history and
local regime fixed, varies an externally specified trading action, and couples
the action and no-action futures through shared initial noise. The resulting
distinction is not flow matching versus diffusion or state-level versus
message-level generation, but joint action conditioning versus an explicit
passive/action factorization.

State-level generation additionally requires geometric consistency among
spreads, quotes, and ordered price levels. LOB-Bench emphasizes that LOB
generators should be assessed with market-specific distributions, temporal
statistics, and response diagnostics rather than a single reconstruction
error \cite{nagyLOBBenchBenchmarkingGenerative2025}. We use structured output
processing in the LOB instantiation and evaluate its remaining geometric errors
separately from passive realism and action responsiveness.

\subsection{Flow matching and paired residual modeling}

Flow matching provides simulation-free vector-field regression along a
probability path, while conditional variants incorporate task context
\cite{lipman2022flow,tongImprovingGeneralizingFlowbased2024}. Center--residual
generative models likewise combine a predictive center with stochastic
residuals, including CARD's deterministic-predictor/uncertainty decomposition
and flow-based time-series forecasting guided toward forecast residuals
\cite{hanCARDClassificationRegression2022,xuBridgingLastMile2025}.

These ingredients do not by themselves define paired alternative-action
responses. PAR-FM instead couples a passive field for no-action uncertainty
with an action-gated residual adapter under the same initial noise; their
endpoint difference defines the simulated response. This construction targets
settings in which passive futures are observed but matched futures under
alternative experimental actions are unavailable.

\section{Problem Formulation and Background}
\label{sec:problem}

\subsection{Conditional flow matching}

Given context \(c\), conditional flow matching samples
\(\epsilon\sim\mathcal N(0,I)\),
\(x_1\sim p_{\mathrm{data}}(\cdot\mid c)\), and
\(\lambda\sim\mathcal U[0,1]\). We use the linear path and its constant
target velocity \cite{lipman2022flow,tongImprovingGeneralizingFlowbased2024}:
\[
x_\lambda=(1-\lambda)\epsilon+\lambda x_1,
\qquad
u_\lambda=x_1-\epsilon.
\]
A context-conditioned vector field is trained with
\begin{equation}
\mathcal L_{\mathrm{CFM}}
=
\mathbb E
\left[
\left\|
v_\theta(x_\lambda,\lambda\mid c)-(x_1-\epsilon)
\right\|_2^2
\right].
\label{eq:cfm-background}
\end{equation}
Sampling integrates the learned field from the initial noise. PAR-FM's
residual target and paired fields are defined in Section~\ref{sec:method}.

\subsection{Paired action-responsive sequence generation}

Let \(H_t\) denote an observed history, \(z_t\) an optional context or regime
descriptor, and \(a_t\in\mathcal A\) an externally specified action. We write
\(a\) for \(a_t\) whenever the market-time index is fixed, and write
\[
c_t=(H_t,z_t)
\]
for the complete conditioning context. A stochastic world model
\[
G_\Theta(c_t,a_t,\epsilon),
\qquad
\epsilon\sim\mathcal N(0,I),
\]
generates a future trajectory conditioned on the context, action, and initial
noise.

We seek \emph{paired} rollouts in which the context and initial randomness are
shared while only the externally specified action changes. Let
\(a_\varnothing\) denote the absence of an additional experimental-agent
action, and define
\[
Y_a^\epsilon
=
G_\Theta(c_t,a,\epsilon),
\qquad
Y_\varnothing^\epsilon
=
G_\Theta(c_t,a_\varnothing,\epsilon).
\]

For a domain-specific response functional \(f\), we distinguish the
single-noise paired difference, its context-conditional response, and its
aggregate over evaluation contexts:
\begin{equation}
\begin{aligned}
\widehat\Delta_f(a;c_t,\epsilon)
&=f(Y_a^\epsilon)-f(Y_\varnothing^\epsilon),\\
\Delta_f(a;c_t)
&=\mathbb E_\epsilon
\!\left[\widehat\Delta_f(a;c_t,\epsilon)\right],\\
\overline\Delta_f(a)
&=\mathbb E_{c_t}\!\left[\Delta_f(a;c_t)\right].
\end{aligned}
\label{eq:paired-response}
\end{equation}
The functional \(f\) may extract the complete future trajectory, a terminal
state, or a domain-relevant summary statistic.

This common-random-number coupling avoids variation due solely to independent
noise draws; its variance benefit depends on the covariance induced between
paired outputs \cite{wrightEffectivenessCommonRandom1979}. It does not identify
a causal treatment effect; when
randomized intervention labels are unavailable, Eq.~\eqref{eq:paired-response}
is a constraint-guided simulated response.

\subsection{LOB state and external actions}

We consider a \(K\)-level limit order book containing bid and ask prices
\(p^b_{t,k}\) and \(p^a_{t,k}\), together with their corresponding sizes
\(q^b_{t,k}\) and \(q^a_{t,k}\). Let
\(m_t=(p^b_{t,1}+p^a_{t,1})/2\),
\(s_t=p^a_{t,1}-p^b_{t,1}\), and
\(\delta^{b/a}_{t,k}=p^{b/a}_{t,k}-m_t\). A snapshot is represented as
\[
x_t
=
\left[
m_t,\;
s_t,\;
\delta^b_{t,1:K},\;
\delta^a_{t,1:K},\;
q^b_{t,1:K},\;
q^a_{t,1:K}
\right]
\in\mathbb R^d,
\qquad
d=2+4K.
\]

Three released-coordinate geometric relations are diagnostically relevant: a
positive minimum spread, agreement between the spread and best offsets, and
ordered levels on both sides:
\[
s_t\ge s_{\min},
\qquad
\delta^b_{t,1}=-\frac{s_t}{2},
\qquad
\delta^a_{t,1}=\frac{s_t}{2},
\]
and
\[
\delta^b_{t,1}
\ge\delta^b_{t,2}
\ge\cdots
\ge\delta^b_{t,K},
\qquad
\delta^a_{t,1}
\le\delta^a_{t,2}
\le\cdots
\le\delta^a_{t,K}.
\]
The released size channels may be signed, so our structural-validity claims
cover only this spread and price-level geometry. The final projection also
does not guarantee exact agreement between the redundant spread and best
offsets; their residual inconsistency is evaluated separately.

Let \(N\) be the history length and \(M\) the future horizon. At time \(t\),
the model observes
\[
H_t
=
(x_{t-N+1},\ldots,x_t)
\in\mathbb R^{N\times d}
\]
and generates
\[
Y_t
=
(x_{t+1},\ldots,x_{t+M})
\in\mathbb R^{M\times d}.
\]
The history-only descriptor \(z_t\) summarizes recent trend, volatility,
top-level liquidity, spread, and imbalance, without using future information.
Its complete definitions and coordinate handling are given in
Appendix~\ref{app:lob-context-action}.

The external action \(a_t\) encodes order type, normalized size, and an
optional side-relative offset. It is a state-level conditioning token, not an
order submitted through a matching engine. The same discrete action-token
grid is used to train the public-data constraints and to run the primary
in-grid response diagnostic; the vocabulary, values, and wider diagnostic
sweep are specified in Appendix~\ref{app:lob-context-action}.

For LOB evaluation, Eq.~\eqref{eq:paired-response} is instantiated with
terminal mid-price, average spread, and average top-depth functionals; their
definitions are in Appendix~\ref{app:lob-context-action}. The observed
\(Y_t\) supervises the passive model, whereas public LOB data provide no
matched outcomes for injected actions. The action branch is therefore trained
with the constraints in Section~\ref{sec:action-objectives}, not with observed
intervention targets.

\section{Passive-Action Residual Flow Matching}
\label{sec:method}

\subsection{Core model and output stages}
\label{sec:core-parfm}

Given the conditioning context \(c_t\) defined in
Section~\ref{sec:problem} and an initial noise sample
\[
\epsilon\sim\mathcal N(0,I),
\]
PAR-FM first constructs an unconstrained passive continuation:
\begin{equation}
\widetilde Y_\varnothing
=
\mu_\phi(c_t)
+
\eta_{\mathrm{res}}
R_\varnothing(\epsilon;c_t).
\label{eq:raw-passive}
\end{equation}
Here, \(\mu_\phi(c_t)\) is a deterministic passive center,
\(R_\varnothing\) is a stochastic passive residual-flow endpoint, and
\(\eta_{\mathrm{res}}>0\) is a fixed residual-sample scale. Exact configured
scales are reported in Appendix~\ref{app:action-objective}.

The passive path is then processed by an action-independent model-space
composition operator:
\begin{equation}
B_\varnothing
=
\mathcal C_0
\left(
\widetilde Y_\varnothing;c_t
\right).
\label{eq:passive-base}
\end{equation}
The operator \(\mathcal C_0\) applies the configured passive anchors and
model-space LOB structural transformation. For an action \(a\), the model
generates an action-conditioned residual endpoint from the same initial noise
and adds its difference to the composed passive base:
\begin{equation}
B_a
=
B_\varnothing
+
\eta_{\mathrm{res}}
\left[
R_a(\epsilon;c_t,a)
-
R_\varnothing(\epsilon;c_t)
\right].
\label{eq:action-composition}
\end{equation}
The resulting path is passed through the post-action model-space composition:
\begin{equation}
Y_a^{\mathrm{model}}
=
\mathcal C_1
\left(
B_a;c_t
\right),
\label{eq:model-space-output}
\end{equation}
where \(\mathcal C_1\) reapplies the configured structural transformation and
any configured post-structure anchors after the action residual has been
added.

The objective-matched control in Section~\ref{sec:factorization-control}
routes \(\mu_\phi(c_t)+\eta_{\mathrm{res}}R_a\) directly through the same
\(\mathcal C_0\) and \(\mathcal C_1\) operators, instead of adding
\(\eta_{\mathrm{res}}(R_a-R_\varnothing)\) to \(B_\varnothing\). All other
settings are fixed, and the exact composition is given in
Appendix~\ref{app:output-composition},
Eq.~\eqref{eq:direct-endpoint-composition}.

For datasets represented in standardized coordinates, model-space output is
not yet the reported LOB in released evaluation coordinates. Let \(T^{-1}\)
denote the dataset-specific inverse transformation and let \(P_\Omega\) denote
projection onto the selected released-coordinate geometric constraint set
\(\Omega\). The projected output is
\begin{equation}
Y_a^{\mathrm{proj}}
=
P_\Omega
\left(
T^{-1}
\left(
Y_a^{\mathrm{model}}
\right)
\right).
\label{eq:projected-output}
\end{equation}
The projection \(P_\Omega\) constrains bid offsets to the bid side of the
spread, ask offsets to the ask side, and sorts the levels on each side. It
does not force
\(\delta_1^b=-s/2\) and \(\delta_1^a=s/2\) exactly. Consequently,
\(Y_a^{\mathrm{proj}}\) is quote-side feasible and level-ordered, while exact
best-spread consistency is evaluated separately.

For datasets already evaluated in model coordinates, \(T^{-1}\) is the
identity. Optional evaluation-time moment calibration is denoted \(A_\gamma\),
where \(\gamma\) collects its fixed channels, validation-derived targets,
strengths, and application rules. It follows projection but is disabled in the
primary comparisons; its definition is in
Appendix~\ref{app:calibration}.

This distinction is important. Some model-side anchors are configured after
the model-space structural transformation and may modify an individual
channel, such as the spread, without simultaneously reconstructing all
redundant quote channels. We therefore refer to
\(Y_a^{\mathrm{model}}\) as the model-space output rather than claiming that
it is always geometrically valid. Structural metrics are computed after the
dataset-specific configured post-processing, and exact best-spread consistency
is reported separately.

For \(a=a_\varnothing\), the action gate defined below is zero, giving
\[
R_{a_\varnothing}(\epsilon;c_t,a_\varnothing)
=
R_\varnothing(\epsilon;c_t).
\]
Hence, no action-specific residual is added to the passive base. All paired
rollouts share the same context and initial noise; only the externally
specified action changes.

\subsection{Conditioning encoders and passive center}
\label{sec:passive-center}

Separate, non-shared Transformer--MLP encoders
\cite{vaswaniAttentionAllYou2017} map the common history and regime
\((H_t,z_t)\) to \(h_t^{\mathrm{base}}\) for the passive center and
residual field and to \(h_t^{\mathrm{impact}}\) for the action adapter.

The passive center uses a non-autoregressive Transformer horizon decoder that
predicts all \(M\) future states in parallel. Its proposal is passed through
the model-space center map,
\(\mu_\phi(c_t)=C_{\mathrm{center}}(D_\phi(h_t^{\mathrm{base}},x_t))\),
before both center regression and construction of the stopped-gradient
residual target. Decoder channel construction is detailed in
Appendix~\ref{app:architecture-details}.

The passive center is trained with full-state mean squared error:
\begin{equation}
\mathcal L_{\mathrm{center}}
=
\mathbb E
\left[
\left\|
\mu_\phi(c_t)-Y_t
\right\|_2^2
\right].
\label{eq:center-loss}
\end{equation}
This objective encourages \(\mu_\phi\) to capture the predictable center of
the observed future. Because the complete model is optimized with additional
flow, action-response, validity, and moment objectives, we use the term
\emph{passive center} rather than assuming that it is exactly the conditional
mean of the final jointly trained model.

\subsection{Passive residual flow matching}
\label{sec:passive-flow}

The passive center produces only a deterministic future. To model conditional
uncertainty, PAR-FM trains a flow in residual space.

For an observed future \(Y_t\), the residual target used by the reported
implementation is
\begin{equation}
r^\star
=
\operatorname{sg}
\left[
Y_t-\mu_\phi(c_t)
\right],
\label{eq:residual-target}
\end{equation}
where \(\operatorname{sg}[\cdot]\) denotes stop-gradient. Thus, the passive
CFM objective does not update the center decoder through the residual target.
The residual is not divided by \(\eta_{\mathrm{res}}\): the scalar \(\eta_{\mathrm{res}}\) is applied only
when sampled residuals are composed with the passive center.

We sample
\[
\epsilon\sim\mathcal N(0,I),
\qquad
\lambda\sim\mathcal U[0,1],
\]
and construct the linear path
\[
\xi_\lambda
=
(1-\lambda)\epsilon+\lambda r^\star.
\]
The target velocity is
\[
u_\lambda^\star
=
r^\star-\epsilon.
\]
The passive velocity field
\[
v_\varnothing^\theta
(\xi_\lambda,\lambda\mid h_t^{\mathrm{base}})
\]
is parameterized by a FlowTransformer and trained with
\begin{equation}
\mathcal L_{\mathrm{CFM}}
=
\mathbb E
\left[
\left\|
v_\varnothing^\theta
(\xi_\lambda,\lambda\mid h_t^{\mathrm{base}})
-
(r^\star-\epsilon)
\right\|_2^2
\right].
\label{eq:passive-cfm}
\end{equation}

At inference time, the passive residual trajectory satisfies
\[
\frac{d r_\lambda^\varnothing}{d\lambda}
=
v_\varnothing^\theta
(r_\lambda^\varnothing,\lambda\mid h_t^{\mathrm{base}}),
\qquad
r_0^\varnothing=\epsilon.
\]
The endpoint is
\[
R_\varnothing(\epsilon;c_t)
=
r_1^\varnothing.
\]
Numerical integration settings are given in
Appendix~\ref{app:training-protocol}.

\subsection{Action residual velocity adapter}
\label{sec:action-flow}

Let
\[
e_a=E_a(a)
\]
denote an embedding of the action type, normalized order size, and normalized
price-offset attribute. The action-conditioned velocity field is defined as
an additive perturbation of the passive field:
\begin{equation}
v_a^{\theta,\psi}
(r,\lambda\mid c_t,a)
=
v_\varnothing^\theta
(r,\lambda\mid h_t^{\mathrm{base}})
+
\alpha g(a)
v_{\mathrm{act}}^\psi
(r,\lambda\mid h_t^{\mathrm{impact}},e_a),
\label{eq:action-field}
\end{equation}
where \(v_{\mathrm{act}}^\psi\) is the action residual FlowTransformer and
\(\alpha>0\) is a run-level configured action-response scale. Training and
evaluation use different fixed settings; these multipliers are protocol
values, not estimates of real intervention-effect magnitude. Exact values are
reported in Appendix~\ref{app:action-objective}, and selection-provenance
limits are documented in Appendix~\ref{app:training-protocol}.

For the LOB action representation, the gate is
\begin{equation}
g(a)
=
\mathbf 1[a\neq a_\varnothing]\rho(a),
\label{eq:action-gate}
\end{equation}
where \(\rho(a)\ge0\) is the normalized size feature. Action type and price
offset remain inputs to the adapter; the gate controls only the global
magnitude and makes the direct adapter contribution zero under no action.

The action residual trajectory starts from the same initial noise:
\[
r_0^a=r_0^\varnothing=\epsilon,
\]
and evolves according to
\[
\frac{d r_\lambda^a}{d\lambda}
=
v_a^{\theta,\psi}
(r_\lambda^a,\lambda\mid c_t,a).
\]
Its endpoint is
\[
R_a(\epsilon;c_t,a)
=
r_1^a.
\]
The action-induced flow residual is
\begin{equation}
\Delta R_a
=
R_a(\epsilon;c_t,a)
-
R_\varnothing(\epsilon;c_t).
\label{eq:action-residual}
\end{equation}

For \(a=a_\varnothing\),
\[
g(a_\varnothing)=0,
\]
and therefore
\[
v_{a_\varnothing}^{\theta,\psi}
=
v_\varnothing^\theta,
\qquad
R_{a_\varnothing}
=
R_\varnothing,
\qquad
\Delta R_{a_\varnothing}=0.
\]
This guarantees zero direct adapter contribution to the no-action forward
pass. Because the model is trained jointly, action-related losses may still
update parameters shared with the passive field; the gate should not be
interpreted as complete gradient isolation.

\subsection{Learning action responses without paired intervention labels}
\label{sec:action-objectives}

The LOB datasets contain observed market futures but do not provide matched
futures for multiple externally injected actions under the same context.
Consequently, the action adapter cannot be supervised with observed targets
of the form
\[
Y(a)-Y(a_\varnothing).
\]
We instead optimize differentiable paired constraints over the fixed action
grid \(\mathcal A_{\mathrm{LOB}}\).
Their qualitative directions are motivated by evidence that market- and
limit-order effects vary with side, size, depth, and aggressiveness
\cite{contPriceImpactOrder2014,hautschMarketImpactLimit2012}, but are used here
only as inductive priors.

For efficient training, we use the linear-path identity
\(r^\star=\xi_\lambda+(1-\lambda)u_\lambda^\star\) to form one-step endpoint
approximations
\begin{align}
\widehat R_\varnothing
&=\xi_\lambda+(1-\lambda)
v_\varnothing^\theta(\xi_\lambda,\lambda\mid h_t^{\mathrm{base}}),
\nonumber\\
\widehat R_a
&=\xi_\lambda+(1-\lambda)
v_a^{\theta,\psi}(\xi_\lambda,\lambda\mid c_t,a).
\label{eq:endpoint-approximation}
\end{align}
All actions in a training tuple share \((c_t,\xi_\lambda,\lambda)\). We
compose these endpoints in the same order as Eq.~\eqref{eq:action-composition}
and evaluate constraints in a dataset-specific loss coordinate system before
the final projection and optional calibration. Writing
\(\widehat Y_a^{\mathrm{loss}}\) for this mapped rollout, the complete
composition and coordinate map \(Q_{\mathrm{loss}}\) are given in
Appendix~\ref{app:action-objective}.

For training example \(i\), define the sample-level terminal-mid response in
the loss coordinates by
\[
\widehat\Delta_{m,i}^{\mathrm{term}}(a)
:=
\widehat\Delta_{m,i}^{\mathrm{loss}}(a,M)
=m_M(\widehat Y_{a,i}^{\mathrm{loss}})
-m_M(\widehat Y_{\varnothing,i}^{\mathrm{loss}}).
\]
With shared hinge margin \(\kappa\ge0\), directional market-order response is
encouraged by
\begin{equation}
\mathcal L_{\mathrm{dir}}
=
\mathbb E_i\!\left[
\left[\kappa-\widehat\Delta_{m,i}^{\mathrm{term}}
(a_{\mathrm{B}}^{\mathrm{large}})\right]_+
+\left[\kappa+\widehat\Delta_{m,i}^{\mathrm{term}}
(a_{\mathrm{S}}^{\mathrm{large}})\right]_+
\right],
\label{eq:direction-loss}
\end{equation}
where \([x]_+=\max(x,0)\). Size monotonicity is encouraged by
\begin{align}
\mathcal L_{\mathrm{mono}}
={}&
\mathbb E_i\!\Bigl[
\left[\kappa-
\left(\widehat\Delta_{m,i}^{\mathrm{term}}
(a_{\mathrm{B}}^{\mathrm{large}})
-\widehat\Delta_{m,i}^{\mathrm{term}}
(a_{\mathrm{B}}^{\mathrm{small}})\right)\right]_+
\nonumber\\
&+
\left[\kappa-
\left(\widehat\Delta_{m,i}^{\mathrm{term}}
(a_{\mathrm{S}}^{\mathrm{small}})
-\widehat\Delta_{m,i}^{\mathrm{term}}
(a_{\mathrm{S}}^{\mathrm{large}})\right)\right]_+
\Bigr].
\label{eq:monotonicity-loss}
\end{align}

Additional terms cover pathwise sign, spread widening, top-depth depletion,
response targets, passive-limit behavior, and buy--sell symmetry.
Appendix~\ref{app:action-objective} gives their formulas and weights; the
project artifact contains the code-pinned implementation audit.

The same discrete small/large action grid appears in the main in-grid
responsiveness evaluation. Its sign and monotonicity results therefore verify
that the optimized constraints are satisfied. Separately,
Appendix~\ref{app:action-extrapolation} evaluates interpolation and
extrapolation over a denser action sweep, including out-of-grid market-order
sizes and limit-order offsets across horizons and market strata. Because the
public datasets do not contain randomized outcomes for these interventions,
both evaluations are model-behavior diagnostics rather than empirical causal
effect estimates.

\subsection{LOB model-space composition and released-coordinate projection}
\label{sec:lob-output-pipeline}

The model-side operators \(\mathcal C_0\) and \(\mathcal C_1\) combine
action-independent passive anchors and structural LOB transformations in the
order used by the implementation.

\paragraph{Action-independent passive anchors.}

The primary configurations use dataset-specific model-side moment operators
whose targets do not depend on the candidate action. Their active sets,
placement, and the explicit terminal-mid formula are given in
Appendix~\ref{app:output-composition}; these operators are distinct from
optional evaluation-time calibration.

\paragraph{Model-space structural transformation.}

For a model-space state
\[
\widetilde x
=
[
\widetilde m,\widetilde s,
\widetilde\delta^b_{1:K},
\widetilde\delta^a_{1:K},
\widetilde q^b_{1:K},
\widetilde q^a_{1:K}
],
\]
the structural transformation first constructs
\[
s
=
s_{\min}
+
\operatorname{sp}_{\beta_s}(\widetilde s),
\]
where
\(\operatorname{sp}_{\beta}(u)=\beta^{-1}\log(1+\exp(\beta u))\).
The transformation then sets
\[
\delta_1^b=-\frac{s}{2},
\qquad
\delta_1^a=\frac{s}{2}.
\]
For \(k\ge2\), it constructs positive inter-level gaps:
\[
\mathrm{gap}_k^b
=
\mathrm{gap}_{\min}
+
\operatorname{sp}_{\beta_\ell}(\widetilde\delta_k^b),
\qquad
\mathrm{gap}_k^a
=
\mathrm{gap}_{\min}
+
\operatorname{sp}_{\beta_\ell}(\widetilde\delta_k^a),
\]
and reconstructs
\begin{equation}
\delta_k^b
=
-\frac{s}{2}
-
\sum_{j=2}^{k}\mathrm{gap}_j^b,
\qquad
\delta_k^a
=
\frac{s}{2}
+
\sum_{j=2}^{k}\mathrm{gap}_j^a.
\label{eq:structural-offsets}
\end{equation}
This construction imposes ordered bid and ask offsets in model coordinates.
Exact structural parameters and the interaction with post-structure anchors
are documented in Appendix~\ref{app:output-composition}.

\paragraph{Released-coordinate projection.}

After inverse transformation, \(P_\Omega\) mechanically enforces minimum
spread, quote-side feasibility, and bid/ask ordering in released coordinates;
it does not force exact best-spread consistency. Thus the selected zero
violation rates partly reflect an explicit output constraint rather than a
learned advantage. Exact coordinate rules are given in
Appendix~\ref{app:output-composition}.

\subsection{Training objective}
\label{sec:training-objective}

We jointly optimize the center, passive CFM, and action objectives together
with auxiliary action-velocity, passive path, structural-validity, and moment
terms. The complete weighted objective, passive composites, schedules, and
checkpoint protocol are given in Appendix~\ref{app:training-protocol}; action
terms and dataset-specific weights are in Appendix~\ref{app:action-objective}.

\subsection{Paired inference}
\label{sec:inference}

At inference, the branches encode the same fixed \((H_t,z_t)\), draw one
\(\epsilon\sim\mathcal N(0,I)\), and integrate the passive and every
action-conditioned flow from that shared noise with the same solver. Their
endpoints are composed and projected by
Eqs.~\eqref{eq:raw-passive}--\eqref{eq:projected-output}. For any response
functional \(f\), the shared-noise paired estimator and its aggregate are
\begin{equation}
\begin{aligned}
\widehat\Delta_f^{\mathrm{proj}}(a;c_t,\epsilon)
&=f(Y_a^{\mathrm{proj}})-f(Y_\varnothing^{\mathrm{proj}}),\\
\Delta_f^{\mathrm{proj}}(a;c_t)
&=\mathbb E_\epsilon\!\left[
\widehat\Delta_f^{\mathrm{proj}}(a;c_t,\epsilon)\right],\\
\overline\Delta_f^{\mathrm{proj}}(a)
&=\mathbb E_{c_t}\!\left[\Delta_f^{\mathrm{proj}}(a;c_t)\right].
\end{aligned}
\label{eq:paired-inference-response}
\end{equation}
This is the projected instantiation of Eq.~\eqref{eq:paired-response}.
Primary responses disable \(A_\gamma\); solver and optional branch-processing
rules are in Appendices~\ref{app:training-protocol}
and~\ref{app:calibration}.

\section{Experiments}
\subsection{Experimental Setup}

We evaluate two released ten-level LOB representations: a contiguous
normalized/desensitized LOBench A-share sample\footnote{\url{https://huggingface.co/datasets/mythezone/LOBench-A-share-processed}}
\cite{nagyLOBBenchBenchmarkingGenerative2025} and the NoAuction-DecPre CF7
files from FI-2010 \cite{ntakaris2018benchmark}. LOBench uses
\((N,M)=(16,8)\), a chronological 70/10/20 split, and 3,997 test windows;
FI-2010 uses \((N,M)=(32,16)\), the official train/test files, the final 10\%
of official training windows for validation, and 55,431 test windows. Primary
stride-one windows overlap at adjacent partition boundaries. Preprocessing,
split and purge accounting, and coordinate conventions are in
Appendix~\ref{app:public-data-protocol}.

Passive realism and structural validity use the complete test partitions.
Public-data responses use one fixed deterministic batch per seed (32 LOBench
or 64 FI-2010 contexts) and eight shared-noise samples per action; a larger
time-stratified audit is reported in Appendix~\ref{app:time-block-response}.
Because public data lack randomized injected-action outcomes, these are
constraint diagnostics rather than empirical intervention-effect estimates;
the action grid and subsets are specified in
Appendices~\ref{app:lob-context-action} and~\ref{app:public-data-protocol}.

Comparators are last-state persistence, historical continuation sampling,
three learned sequence baselines, a parameter-matched joint CFM, and the
objective-matched direct-endpoint control. The sequence baselines observe only
no-action futures, so their nonzero-action outputs are negative controls.
Complete construction and output handling are in
Appendices~\ref{app:output-composition} and~\ref{app:public-data-protocol}.

Unless stated otherwise, learned public-data models use seeds \(\{7,11,23\}\),
validation-selected checkpoints, and across-seed means with sample standard
deviations. Primary PAR-FM results disable optional metric calibration but
retain fixed generator-side anchors. Its locked LOBench and FI-2010 evaluation
response scales, 0.60 and 3.62, differ from training and are configured
diagnostics rather than estimated effects; complete disclosures are in
Appendix~\ref{app:public-data-protocol}. ABIDES and adaptation protocols are in
Appendices~\ref{app:abides-audit} and~\ref{app:adaptation-audit}.

\subsection{Evaluation Metrics}

We report six lower-is-better aggregate-moment errors: return standard
deviation; spread mean; and top-depth and imbalance means and standard
deviations. Selected validity rates cover minimum spread, quote-side placement,
and within-side ordering, summarized by \(V_{\mathrm{quote}}\) and
\(V_{\mathrm{ord}}\). Projection mechanically zeros these selected rates for
projected outputs and does not establish complete exchange feasibility. Paired
responsiveness reports terminal-mid, average-spread, and average-top-depth
changes together with seed-level aggregate direction and small/large ordering.
On public data these diagnose prescribed constraints, not intervention-effect
accuracy. Appendix~\ref{app:evaluation-metrics} gives all formulas and scope
definitions.

\subsection{Public-Data Results}
\label{sec:main-results}

Tables~\ref{tab:main-realism} and~\ref{tab:main-response-validity} separate
no-action moment fidelity from action-conditioned model behavior and structural
validity. This is
important because a deterministic continuation can match short-horizon moments
without supporting injected actions.

\begin{table*}[t]
\centering
\scriptsize
\caption{Passive-realism errors on the complete test partitions (three-seed
mean $\pm$ sample standard deviation; lower is better). Here
$a\mathrm{e}b=a\times10^b$; bold marks each column minimum and $^\dagger$
denotes a non-interactive baseline.}
\label{tab:main-realism}
\resizebox{\textwidth}{!}{
\begin{tabular}{llcccccc}
\toprule
Dataset & Model
& Return std.
& Spread mean
& Depth mean
& Depth std.
& Imb. mean
& Imb. std. \\
\midrule
LOBench
& Historical continuation sampling$^\dagger$
& $6.90\mathrm{e}{-2}\!\pm\!2.22\mathrm{e}{-2}$
& $9.22\mathrm{e}{-5}\!\pm\!6.14\mathrm{e}{-6}$
& $1.60\mathrm{e}{-1}\!\pm\!5.50\mathrm{e}{-3}$
& $3.38\mathrm{e}{-1}\!\pm\!2.61\mathrm{e}{-2}$
& $3.35\mathrm{e}{-1}\!\pm\!8.58\mathrm{e}{-3}$
& $1.52\mathrm{e}{-1}\!\pm\!2.04\mathrm{e}{-3}$ \\
& Last state$^\dagger$
& $1.18\mathrm{e}{-3}\!\pm\!0$
& $\mathbf{0}\!\pm\!0$
& $7.35\mathrm{e}{-4}\!\pm\!0$
& $\mathbf{3.77\mathrm{e}{-4}}\!\pm\!0$
& $\mathbf{5.69\mathrm{e}{-4}}\!\pm\!0$
& $\mathbf{1.13\mathrm{e}{-4}}\!\pm\!0$ \\
& Transformer horizon
& $1.31\mathrm{e}{-3}\!\pm\!1.32\mathrm{e}{-4}$
& $6.92\mathrm{e}{-3}\!\pm\!1.68\mathrm{e}{-3}$
& $4.46\mathrm{e}{-2}\!\pm\!3.15\mathrm{e}{-2}$
& $1.22\mathrm{e}{-1}\!\pm\!2.98\mathrm{e}{-3}$
& $2.94\mathrm{e}{-2}\!\pm\!8.61\mathrm{e}{-3}$
& $4.39\mathrm{e}{-2}\!\pm\!5.82\mathrm{e}{-3}$ \\
& Causal AR Transformer
& $8.08\mathrm{e}{-3}\!\pm\!7.87\mathrm{e}{-4}$
& $4.11\mathrm{e}{-2}\!\pm\!2.84\mathrm{e}{-2}$
& $1.32\mathrm{e}{-1}\!\pm\!9.54\mathrm{e}{-2}$
& $1.21\mathrm{e}{-1}\!\pm\!8.13\mathrm{e}{-3}$
& $1.84\mathrm{e}{-2}\!\pm\!1.39\mathrm{e}{-2}$
& $5.87\mathrm{e}{-2}\!\pm\!4.38\mathrm{e}{-3}$ \\
& Diffusion Transformer
& $1.47\mathrm{e}{-1}\!\pm\!3.75\mathrm{e}{-2}$
& $3.01\mathrm{e}{-2}\!\pm\!1.43\mathrm{e}{-2}$
& $2.12\mathrm{e}{-1}\!\pm\!1.37\mathrm{e}{-1}$
& $1.24\mathrm{e}{-1}\!\pm\!1.89\mathrm{e}{-2}$
& $8.76\mathrm{e}{-2}\!\pm\!6.10\mathrm{e}{-2}$
& $3.37\mathrm{e}{-2}\!\pm\!1.12\mathrm{e}{-2}$ \\
& Matched joint CFM
& $7.19\mathrm{e}{-2}\!\pm\!9.88\mathrm{e}{-3}$
& $1.78\mathrm{e}{-2}\!\pm\!2.61\mathrm{e}{-3}$
& $3.70\mathrm{e}{-2}\!\pm\!2.98\mathrm{e}{-2}$
& $6.65\mathrm{e}{-2}\!\pm\!2.05\mathrm{e}{-2}$
& $2.08\mathrm{e}{-2}\!\pm\!1.26\mathrm{e}{-2}$
& $4.57\mathrm{e}{-2}\!\pm\!8.77\mathrm{e}{-3}$ \\
& PAR-FM (ours)
& $\mathbf{9.66\mathrm{e}{-5}}\!\pm\!1.37\mathrm{e}{-5}$
& $1.45\mathrm{e}{-3}\!\pm\!1.24\mathrm{e}{-4}$
& $\mathbf{7.04\mathrm{e}{-4}}\!\pm\!0$
& $6.91\mathrm{e}{-2}\!\pm\!3.44\mathrm{e}{-8}$
& $2.65\mathrm{e}{-2}\!\pm\!2.77\mathrm{e}{-3}$
& $5.01\mathrm{e}{-2}\!\pm\!4.50\mathrm{e}{-3}$ \\
\midrule
FI-2010
& Historical continuation sampling$^\dagger$
& $6.41\mathrm{e}{-4}\!\pm\!4.72\mathrm{e}{-5}$
& $9.60\mathrm{e}{-7}\!\pm\!3.67\mathrm{e}{-7}$
& $6.55\mathrm{e}{-4}\!\pm\!1.29\mathrm{e}{-4}$
& $8.69\mathrm{e}{-4}\!\pm\!2.15\mathrm{e}{-4}$
& $1.61\mathrm{e}{-2}\!\pm\!6.30\mathrm{e}{-4}$
& $2.24\mathrm{e}{-2}\!\pm\!1.81\mathrm{e}{-4}$ \\
& Last state$^\dagger$
& $1.17\mathrm{e}{-3}\!\pm\!0$
& $\mathbf{1.04\mathrm{e}{-8}}\!\pm\!0$
& $\mathbf{1.27\mathrm{e}{-7}}\!\pm\!0$
& $\mathbf{1.56\mathrm{e}{-7}}\!\pm\!0$
& $\mathbf{1.89\mathrm{e}{-5}}\!\pm\!0$
& $\mathbf{6.60\mathrm{e}{-6}}\!\pm\!0$ \\
& Transformer horizon
& $1.14\mathrm{e}{-3}\!\pm\!1.78\mathrm{e}{-5}$
& $6.21\mathrm{e}{-6}\!\pm\!1.75\mathrm{e}{-6}$
& $6.47\mathrm{e}{-4}\!\pm\!4.48\mathrm{e}{-4}$
& $6.83\mathrm{e}{-3}\!\pm\!2.97\mathrm{e}{-4}$
& $2.04\mathrm{e}{-2}\!\pm\!3.09\mathrm{e}{-2}$
& $3.62\mathrm{e}{-2}\!\pm\!4.09\mathrm{e}{-3}$ \\
& Causal AR Transformer
& $1.09\mathrm{e}{-3}\!\pm\!8.42\mathrm{e}{-5}$
& $8.10\mathrm{e}{-6}\!\pm\!4.63\mathrm{e}{-6}$
& $8.43\mathrm{e}{-4}\!\pm\!4.74\mathrm{e}{-4}$
& $6.21\mathrm{e}{-3}\!\pm\!5.53\mathrm{e}{-4}$
& $3.45\mathrm{e}{-3}\!\pm\!1.96\mathrm{e}{-3}$
& $3.50\mathrm{e}{-2}\!\pm\!6.97\mathrm{e}{-3}$ \\
& Diffusion Transformer
& $1.54\mathrm{e}{-3}\!\pm\!2.63\mathrm{e}{-4}$
& $6.85\mathrm{e}{-6}\!\pm\!6.80\mathrm{e}{-6}$
& $1.53\mathrm{e}{-3}\!\pm\!7.59\mathrm{e}{-4}$
& $5.91\mathrm{e}{-3}\!\pm\!4.49\mathrm{e}{-5}$
& $1.21\mathrm{e}{-2}\!\pm\!4.05\mathrm{e}{-3}$
& $3.85\mathrm{e}{-2}\!\pm\!4.44\mathrm{e}{-3}$ \\
& Matched joint CFM
& $1.06\mathrm{e}{-3}\!\pm\!2.07\mathrm{e}{-4}$
& $3.38\mathrm{e}{-5}\!\pm\!1.88\mathrm{e}{-5}$
& $1.21\mathrm{e}{-3}\!\pm\!7.43\mathrm{e}{-4}$
& $1.95\mathrm{e}{-3}\!\pm\!6.76\mathrm{e}{-4}$
& $1.55\mathrm{e}{-2}\!\pm\!1.06\mathrm{e}{-2}$
& $7.52\mathrm{e}{-3}\!\pm\!5.24\mathrm{e}{-3}$ \\
& PAR-FM (ours)
& $\mathbf{4.07\mathrm{e}{-4}}\!\pm\!1.94\mathrm{e}{-6}$
& $9.27\mathrm{e}{-5}\!\pm\!8.51\mathrm{e}{-8}$
& $6.92\mathrm{e}{-4}\!\pm\!1.89\mathrm{e}{-4}$
& $6.33\mathrm{e}{-3}\!\pm\!1.68\mathrm{e}{-4}$
& $2.53\mathrm{e}{-3}\!\pm\!1.62\mathrm{e}{-3}$
& $2.77\mathrm{e}{-2}\!\pm\!1.62\mathrm{e}{-3}$ \\
\bottomrule
\end{tabular}
}
\end{table*}

\begin{table*}[t]
\centering
\scriptsize
\caption{Public-data paired responses and selected structural validity.
Entries are three-seed means; nonzero sample standard deviations follow
$\pm$, exact zero means all seed values are zero, and $^\dagger$ denotes a
non-interactive reference. Sequence baselines are
shown before projection; flow rows use their primary structural outputs.
Projection removes the three reported sequence-baseline violations without
changing their response columns.}
\label{tab:main-response-validity}
\resizebox{\textwidth}{!}{
\begin{tabular}{llccccccc}
\toprule
Dataset & Model
& Buy impact
& Sell impact
& Buy mono. $\uparrow$
& Sell mono. $\uparrow$
& $V_{\mathrm{spread}}\downarrow$
& $V_{\mathrm{quote}}\downarrow$
& $V_{\mathrm{ord}}\downarrow$ \\
\midrule
LOBench
& Historical continuation sampling$^\dagger$
& $0$ & $0$ & $0$ & $0$ & $0$ & $7.61\mathrm{e}{-3}$ & $9.39\mathrm{e}{-4}$ \\
& Last state$^\dagger$
& $0$ & $0$ & $0$ & $0$ & $0$ & $1.37\mathrm{e}{-2}$ & $1.70\mathrm{e}{-3}$ \\
& Transformer horizon
& $4.45\mathrm{e}{-4}\!\pm\!1.29\mathrm{e}{-3}$
& $4.01\mathrm{e}{-4}\!\pm\!2.27\mathrm{e}{-3}$
& $0$ & $1.000$ & $0.641$ & $0.163$ & $0.416$ \\
& Causal AR Transformer
& $3.36\mathrm{e}{-3}\!\pm\!1.05\mathrm{e}{-2}$
& $-2.22\mathrm{e}{-3}\!\pm\!6.32\mathrm{e}{-3}$
& $0$ & $1.000$ & $0.100$ & $0.660$ & $0.485$ \\
& Diffusion Transformer
& $2.18\mathrm{e}{-2}\!\pm\!2.36\mathrm{e}{-2}$
& $1.93\mathrm{e}{-2}\!\pm\!1.15\mathrm{e}{-2}$
& $1.000$ & $0$ & $0.589$ & $0.370$ & $0.487$ \\
& Matched joint CFM
& $1.340\!\pm\!0.131$
& $-1.010\!\pm\!0.191$
& $1.000$ & $1.000$ & $0$ & $0$ & $0$ \\
& PAR-FM (ours)
& $0.162\!\pm\!0.016$
& $-0.173\!\pm\!0.025$
& $1.000$ & $1.000$ & $0$ & $0$ & $0$ \\
\midrule
FI-2010
& Historical continuation sampling$^\dagger$
& $0$ & $0$ & $0$ & $0$ & $0$ & $0$ & $0$ \\
& Last state$^\dagger$
& $0$ & $0$ & $0$ & $0$ & $0$ & $0$ & $0$ \\
& Transformer horizon
& $-2.75\mathrm{e}{-6}\!\pm\!4.17\mathrm{e}{-6}$
& $-2.79\mathrm{e}{-6}\!\pm\!2.82\mathrm{e}{-6}$
& $0.333\!\pm\!0.577$ & $0.333\!\pm\!0.577$
& $0$ & $5.24\mathrm{e}{-2}$ & $1.55\mathrm{e}{-4}$ \\
& Causal AR Transformer
& $2.72\mathrm{e}{-5}\!\pm\!3.27\mathrm{e}{-5}$
& $2.39\mathrm{e}{-5}\!\pm\!4.27\mathrm{e}{-5}$
& $0.667\!\pm\!0.577$ & $0.333\!\pm\!0.577$
& $7.14\mathrm{e}{-6}$ & $4.65\mathrm{e}{-2}$ & $5.11\mathrm{e}{-3}$ \\
& Diffusion Transformer
& $3.07\mathrm{e}{-3}\!\pm\!1.18\mathrm{e}{-3}$
& $3.78\mathrm{e}{-3}\!\pm\!1.84\mathrm{e}{-3}$
& $0.667\!\pm\!0.577$ & $0$
& $1.32\mathrm{e}{-3}$ & $4.57\mathrm{e}{-2}$ & $5.96\mathrm{e}{-4}$ \\
& Matched joint CFM
& $0.092\!\pm\!0.026$
& $-0.088\!\pm\!0.013$
& $1.000$ & $1.000$ & $0$ & $0$ & $0$ \\
& PAR-FM (ours)
& $0.036\!\pm\!0.025$
& $-0.033\!\pm\!0.021$
& $1.000$ & $1.000$ & $0$ & $0$ & $0$ \\
\bottomrule
\end{tabular}
}
\end{table*}

Last-state persistence has the lowest mean error on four of six LOBench moments
and five of six FI-2010 moments, but it is deterministic and non-interactive;
historical continuation sampling is likewise non-interactive and has small
LOBench quote-side and ordering violations. Neither interactive flow uniformly
dominates passive realism: PAR-FM and matched joint CFM each have the lower mean
error on three of six moments on both datasets. This descriptive count cannot
isolate factorization because their auxiliary objectives and anchors differ.

Both interactive flows satisfy the prescribed aggregate sign and size ordering
with zero selected post-processed violations, but the public datasets cannot
rank their response magnitudes against experimental outcomes. Sequence-model
responses are out-of-support negative controls because those models receive no
action supervision. The larger temporal audit retains 1.000 context-level sign
and adjacent monotonicity while showing a purged-LOBench response-scale
trade-off rather than uniform uncertainty dominance. Appendices
\ref{app:paired-bootstrap}, \ref{app:efficiency},
\ref{app:time-block-response}, and~\ref{app:complete-validity} report the
distinct per-window bootstrap estimand, inference efficiency, complete
block-aware audit, and raw/projected validity results.

\subsection{Objective-Matched Factorization Control}
\label{sec:factorization-control}

The public-data comparison does not by itself attribute differences to
factorization because the matched joint CFM differs in auxiliary objectives
and anchors. We therefore use an objective-matched control that changes only
the final composition. Table~\ref{tab:factorization-control} summarizes dense
market-action responses. Both compositions preserve the prescribed sign and size ordering
for every tested side, size, and seed. On FI-2010, paired difference reduces
mean conditional response noise by 34\% and mean response standard error by
67\% relative to direct endpoint. The LOBench differences are small and mixed,
so the experiment does not establish a universal variance advantage.
On the larger time-stratified FI-2010 audit, the corresponding point reductions
are approximately 35\% and 70\%, and both the block-64 and block-128 sensitivity
intervals remain below zero. Response-normalized SE is also lower, whereas the
response-normalized conditional-noise intervals include zero.

\begin{table}[!t]
\centering
\small
\caption{Objective-matched factorization control on fixed response subsets over
three seeds (lower is better). Within each dataset, the compositions have
identical parameter counts and attain 1.000 direction accuracy and size
monotonicity.}
\label{tab:factorization-control}
\begin{tabular*}{\columnwidth}{@{\extracolsep{\fill}}llcc@{}}
\toprule
Dataset & Composition & Noise $\downarrow$ & SE $\downarrow$ \\
\midrule
LOBench & Paired difference & $7.090\mathrm{e}{-3}$ & $2.020\mathrm{e}{-4}$ \\
        & Direct endpoint   & $6.604\mathrm{e}{-3}$ & $1.988\mathrm{e}{-4}$ \\
LOBench purged & Paired difference & $6.937\mathrm{e}{-3}$ & $1.982\mathrm{e}{-4}$ \\
               & Direct endpoint   & $6.931\mathrm{e}{-3}$ & $2.089\mathrm{e}{-4}$ \\
FI-2010 & Paired difference & $5.211\mathrm{e}{-4}$ & $1.872\mathrm{e}{-5}$ \\
        & Direct endpoint   & $7.934\mathrm{e}{-4}$ & $5.639\mathrm{e}{-5}$ \\
\bottomrule
\end{tabular*}
\end{table}

Passive realism is likewise mixed rather than uniformly improved. Paired
difference has the lower across-seed mean on five of six selected moments on
the original LOBench split and all six on FI-2010, but several differences are
numerically small; on purged LOBench it is lower on three, direct endpoint on
two, and one is tied. We therefore use this experiment to establish controlled
comparability and non-degradation of economic response constraints, not broad
superiority of factorization.

\subsection{Paired-Intervention Audit in ABIDES}
\label{sec:abides-audit}

The preceding public-data experiments test passive fidelity, prescribed
response behavior, and the effect of final composition, but they cannot
determine whether response magnitudes match paired action outcomes. We
therefore construct exact branches in the ABIDES agent-based
market simulator \cite{balchHowEvaluateTrading2019,
byrdABIDESHighFidelityMultiAgent2020}. Each branch begins from the same
simulator state and background-agent realization and differs only in the
experimental market-order size. We compare staged PAR-FM with a
parameter-matched staged joint CFM using normalized action-effect MAE over
nonzero actions and five seeds. Positive \(\Delta\) in
Table~\ref{tab:abides-confirmation} favors the joint model; the complete
aggregation and branching protocol is in Appendix~\ref{app:abides-audit}.

\begin{table}[!t]
\centering
\small
\caption{Locked ABIDES confirmation (five-seed mean $\pm$ sample standard
deviation). Paired 95\% hierarchical-bootstrap intervals report
$\Delta=\mathrm{MAE}_{\mathrm{PAR}}-\mathrm{MAE}_{\mathrm{joint}}$; positive
values favor joint CFM.}
\label{tab:abides-confirmation}
\resizebox{\columnwidth}{!}{
\begin{tabular}{rccc}
\toprule
Action labels & Staged joint & Staged PAR-FM & $\Delta$ [95\% CI] \\
\midrule
1\%   & $0.356\pm0.002$ & $0.433\pm0.030$ & $0.077\ [0.058,0.105]$ \\
5\%   & $0.360\pm0.002$ & $0.396\pm0.014$ & $0.036\ [0.023,0.049]$ \\
10\%  & $0.362\pm0.005$ & $0.390\pm0.009$ & $0.028\ [0.022,0.039]$ \\
25\%  & $0.367\pm0.008$ & $0.380\pm0.005$ & $0.013\ [0.004,0.022]$ \\
100\% & $0.388\pm0.016$ & $0.390\pm0.008$ & $0.002\ [-0.014,0.021]$ \\
\bottomrule
\end{tabular}
}
\end{table}

The action-label subsets are nested; because label fraction and optimizer steps
co-vary under early stopping, non-monotone trends cannot be attributed to label
count alone (Appendix~\ref{app:abides-audit}).

From 1\% through 25\% supervision, every paired interval lies above zero and
the staged joint model has lower error. At 100\%, the difference is 0.002 with
interval $[-0.014,0.021]$; without a prespecified equivalence margin, this
establishes neither superiority nor equivalence. Full-supervision action-subset
intervals also include zero. The audit therefore supports no label-efficiency
advantage for PAR-FM: it separates public-data constraint satisfaction from
error against known simulator outcomes, not real-market causal effects.

\subsection{Frozen-Passive New-Action Adaptation}
\label{sec:action-adaptation}

Table~\ref{tab:action-adaptation} reports the adaptation results. The
architectures start from separately trained checkpoints, with mean
pre-adaptation new-action MAEs of 0.5549 for PAR-FM and 0.4810 for joint
CFM. Updating the PAR-FM adapter reduces its own error by 10.7--13.7\%
across the three budgets. Joint fine-tuning reaches lower final errors
at each budget. At 128 contexts, updating a comparable share of the joint
parameters (49.4\%) yields a normalized no-action drift of 0.2769. The PAR-FM
adapter updates 50.4\% of its model's parameters. Its no-action guarantee
follows from the gate and the fixed passive computation. Previously seen
nonzero actions still pass through the adapter, so we evaluate them
separately. Appendix~\ref{app:adaptation-audit} gives the masks, fill
fractions, old-action errors, and paired intervals for the main comparisons.

\section{Discussion}
\label{sec:discussion}

Together, the experiments characterize a trade-off rather than uniform
dominance. Public data show comparable passive realism and prescribed
responsiveness; objective-matched controls indicate lower response-estimation
variability on FI-2010 but mixed LOBench evidence. Exact ABIDES branches favor
joint conditioning at 1\%--25\% labels and are inconclusive at full supervision,
whereas updating only PAR-FM's action adapter with the passive branch frozen
preserves passive rollouts exactly at the cost of higher new-action error.

Public-data responses are constraint-induced, not causal. State-level tokens
omit matching, fills, queues, and strategic feedback; projection mechanically
enforces selected constraints, and six moments cannot establish complete
realism. Simulator evidence is configuration-specific and data use is
license-dependent. PAR-FM should not guide live execution or manipulation.

\bibliographystyle{ACM-Reference-Format}
\bibliography{reference}

\clearpage
\appendix
\section{Supplementary Method and Implementation Details}
\label{app:method-implementation}

\subsection{Notation and Tensor Dimensions}
\label{app:notation}

Market time is denoted by \(t\), forecast position by
\(h\in\{1,\ldots,M\}\), and continuous flow time by
\(\lambda\in[0,1]\). Flow time is never denoted by \(s\), which is reserved
for spread. Table~\ref{tab:notation} fixes the remaining symbols used in the
method.

\begin{table*}[t]
\centering
\small
\caption{Notation and implementation dimensions for the public LOB models.}
\label{tab:notation}
\begin{tabular}{lll}
\toprule
Symbol & Shape/value & Meaning \\
\midrule
\(B\) & scalar & batch size \\
\(N,M\) & LOBench: 16, 8; FI-2010: 32, 16 & history length and forecast horizon \\
\(K,d,d_z,d_a\) & 10, 42, 5, 8 & levels per side; state, regime, and action dimensions \\
\(H_t\) & \(B\times N\times d\) & observed state history ending at market time \(t\) \\
\(Y_t,\mu_\phi\) & \(B\times M\times d\) & observed future and passive center path \\
\(z_t,a_t\) & \(B\times d_z,\ B\times d_a\) & history-derived regime and injected action token \\
\(\lambda\) & \(B\), broadcast to \(B\times1\times1\) & continuous flow time \\
\(\epsilon,r_\lambda,R\) & \(B\times M\times d\) & initial noise, flow state, and endpoint \\
\(R_\varnothing,R_a\) & \(B\times M\times d\) & passive and action-conditioned residual endpoints \\
\(\widetilde Y_\varnothing,B_\varnothing,B_a\) & \(B\times M\times d\) & unconstrained passive path, composed passive base, and action-composed path \\
\(m,s\) & \(B\times M\) & mid-price and spread paths \\
\(\delta^{b/a},q^{b/a}\) & \(B\times M\times K\) & bid/ask offsets and released size channels \\
\(\rho,\omega\) & scalar per sample & normalized action size and side-relative offset feature \\
\(\eta_{\mathrm{res}},\alpha\) & scalar per run & passive residual sample scale and action multiplier \\
\(\varepsilon_{\mathrm{num}}\) & positive scalar & fixed numerical stabilizer \\
\(\widehat\Delta_f,\Delta_f,\overline\Delta_f\) & shape follows \(f\) & sample, context-conditional, and aggregate paired responses \\
\bottomrule
\end{tabular}
\end{table*}

\subsection{LOB Context, Action, and Response Definitions}
\label{app:lob-context-action}

The five-dimensional local descriptor is computed exclusively from the
observed history:
\[
z_t=f_z(H_t)
=
[z_t^{\mathrm{trend}},z_t^{\mathrm{vol}},z_t^{\mathrm{liq}},
z_t^{\mathrm{spread}},z_t^{\mathrm{imb}}].
\]
Its components are
\begin{align}
z_t^{\mathrm{trend}}
&=m_t-m_{t-N+1},
\\
z_t^{\mathrm{vol}}
&=\operatorname{Std}_{j=t-N+2,\ldots,t}(m_j-m_{j-1}),
\\
z_t^{\mathrm{liq}}
&=\frac{1}{N}\sum_{j=t-N+1}^{t}(q^b_{j,1}+q^a_{j,1}),
\\
z_t^{\mathrm{spread}}
&=\frac{1}{N}\sum_{j=t-N+1}^{t}s_j,
\\
z_t^{\mathrm{imb}}
&=\frac{1}{N}\sum_{j=t-N+1}^{t}
\frac{
\sum_{k=1}^{K}q^b_{j,k}-\sum_{k=1}^{K}q^a_{j,k}
}{
\sum_{k=1}^{K}|q^b_{j,k}|+
\sum_{k=1}^{K}|q^a_{j,k}|+
\varepsilon_{\mathrm{num}}
}.
\label{eq:regime-imbalance}
\end{align}
The absolute-size denominator in Eq.~\eqref{eq:regime-imbalance} remains
well-defined for signed standardized size channels and reduces to the usual
total-depth denominator when sizes are nonnegative. These descriptors are
local microstructure summaries rather than macroeconomic regimes. During
FI-2010 fine-tuning and evaluation, anchor targets derived from them are mapped
to normalized state coordinates; evaluation statistics are computed after
inverse transformation.

The eight-dimensional action token is
\[
a_t=[\mathbf e(o_t),\rho_t,\omega_t],
\]
where \(\mathbf e(o_t)\in\{0,1\}^6\) encodes
\[
\begin{aligned}
\mathcal O=\{&\mathrm{no\ action},\mathrm{market\ buy},
\mathrm{market\ sell},\\
&\mathrm{limit\ buy},\mathrm{limit\ sell},\mathrm{cancel}\},
\end{aligned}
\]
\(\rho_t\ge0\) is normalized size, and \(\omega_t\) is a normalized
side-relative offset. Offset is only a conditioning attribute: the model does
not construct an order price or submit the token through a matching engine.
Market and no-action tokens use zero offset, and no action also uses
\(\rho_t=0\). The cancel token is reserved but unused in the reported grids.

The public-data training and primary in-grid diagnostic use
\[
\begin{aligned}
\mathcal A_{\mathrm{LOB}}=\{&a_\varnothing,
a_{\mathrm B}^{\mathrm{small}},a_{\mathrm B}^{\mathrm{large}},
a_{\mathrm S}^{\mathrm{small}},\\
&a_{\mathrm S}^{\mathrm{large}},a_{\mathrm{LB}},a_{\mathrm{LS}}\}.
\end{aligned}
\]
Market sizes are \(0.25\) and \(0.90\); the passive-limit size and offset are
\(0.50\) and \(1.0\). The dense diagnostic uses
\[
\begin{aligned}
\text{market sizes}&:\ \{0.10,0.25,0.40,0.60,0.75,0.90,1.10\},\\
\text{limit offsets}&:\ \{0,0.5,1,2,3\}.
\end{aligned}
\]
Values outside the training grid are extrapolation inputs, not clipped
features.

Because the final projection need not preserve agreement among the redundant
spread and best-offset channels, we separately report
\[
e^{\mathrm{bs}}_{i,h}
:=
\left|\delta^a_{i,h,1}-\delta^b_{i,h,1}-s_{i,h}\right|,
\qquad
E_{\mathrm{bs}}
:=E_{\mathrm{best\text{-}spread}}
=\mathbb E_{i,h}\!\left[e^{\mathrm{bs}}_{i,h}\right].
\]
The expectation averages over evaluated trajectories \(i\) and forecast
positions \(h=1,\ldots,M\).
The three primary LOB response functionals are
\begin{align}
f_m(Y)&=m_M(Y),
\\
f_s(Y)&=\frac{1}{M}\sum_{h=1}^{M}s_h(Y),
\\
f_d(Y)&=\frac{1}{M}\sum_{h=1}^{M}
\left[q^b_{h,1}(Y)+q^a_{h,1}(Y)\right].
\end{align}
They define context-conditional terminal-mid, average-spread, and
average-top-depth responses via
\[
\begin{aligned}
\Delta_m(a;c_t)&=\Delta_{f_m}(a;c_t),
&\Delta_s(a;c_t)&=\Delta_{f_s}(a;c_t),\\
\Delta_d(a;c_t)&=\Delta_{f_d}(a;c_t).
\end{aligned}
\]

\subsection{Architecture and Center-Decoder Details}
\label{app:architecture-details}

The passive center uses a non-autoregressive Transformer horizon decoder. It
combines the encoded context and last observed state with learned horizon
queries and predicts all future positions without feeding generated states
back into later positions. For bid and ask sizes, the implementation predicts
residual changes relative to the most recent book:
\[
\overline q^b_{h,1:K}
=q^b_{t,1:K}+\beta_q\widetilde q^b_{h,1:K},
\qquad
\overline q^a_{h,1:K}
=q^a_{t,1:K}+\beta_q\widetilde q^a_{h,1:K},
\]
with \(\beta_q=0.10\). The remaining channels are taken directly from the
horizon-decoder proposal. The complete proposal is then passed through
\(C_{\mathrm{center}}\) before the center loss and stopped-gradient residual
target are constructed.

\subsection{Model-Space Anchors and Released-Coordinate Projection}
\label{app:output-composition}

\paragraph{Objective-matched direct-endpoint control.}
For the nonzero-action branch, the control used in
Section~\ref{sec:factorization-control} computes
\begin{align}
B_a^{\mathrm{dir}}
&=
\mathcal C_0
\left(
\mu_\phi(c_t)
+\eta_{\mathrm{res}}R_a(\epsilon;c_t,a);c_t
\right),
\nonumber\\
Y_a^{\mathrm{dir,model}}
&=
\mathcal C_1
\left(
B_a^{\mathrm{dir}};c_t
\right).
\label{eq:direct-endpoint-composition}
\end{align}
Thus, it routes the action endpoint through the same anchors and structural
maps but does not form
\(B_\varnothing+\eta_{\mathrm{res}}(R_a-R_\varnothing)\). Architecture,
objectives, anchors, schedule, seeds, and within-dataset parameter count are
otherwise fixed.

The passive branch may apply history- or regime-dependent anchors before
the action residual is added. The reported implementation includes a
terminal-mid anchor that shifts the passive path so that its terminal mid
returns to the most recent observed mid:
\begin{equation}
m_h
\leftarrow
m_h+(m_t-m_M),
\qquad h=1,\ldots,M.
\label{eq:terminal-mid-anchor}
\end{equation}
This constant shift changes the passive level without changing within-horizon
returns. In the primary public-data configurations, LOBench additionally uses
anchors for return volatility, liquidity, and the standard deviation of top
depth; FI-2010 uses anchors for return volatility and spread. Neither uses an
imbalance anchor. Most act on the passive branch before the action residual;
the FI-2010 spread operator instead acts after the structural map on each
candidate. Their targets do not depend on the action label, and the operators
are distinct from optional evaluation-time calibration.

For the structural map in Section~\ref{sec:lob-output-pipeline}, the reported
configurations use \(\beta_s=\beta_\ell=200\) and
\(\mathrm{gap}_{\min}=0\). Some
configurations apply a spread anchor after the model-space structural map.
Such an anchor can modify the explicit spread without reconstructing the
redundant best-offset channels, so model-space output is not assumed to remain
exactly best-spread consistent.

For standardized data, the output is inverse transformed before applying
\(P_\Omega\) in released coordinates. The projection enforces minimum spread,
places bid offsets on the bid side and ask offsets on the ask side, and sorts
levels on each side. It does not force
\(\delta_1^b=-s/2\) and \(\delta_1^a=s/2\). When projection is disabled,
\(P_\Omega\) is the identity. The reported structural metrics are computed
after the configured post-processing. Released coordinates are normalized or
decimal-precision representations, not recovered currency and share units.

\subsection{Optional Moment Calibration}
\label{app:calibration}

Moment calibration is an optional output-processing component separate from
the PAR-FM factorization and is disabled in every primary comparison. The
configuration \(\gamma\) collects the enabled statistics, their
validation-derived targets and strengths \(\lambda_u\), and their fixed
application order. For
LOBench-derived snapshots it acts in released coordinates; for FI-2010 the
output is first inverse transformed and projected. When enabled, the final
output is
\begin{equation}
Y_a^{\mathrm{cal}}
=
A_\gamma
\left(
Y_a^{\mathrm{proj}}
\right).
\label{eq:cal-output}
\end{equation}
Given a scalar market
statistic \(u_{i,h}\) for generated trajectory \(i\) and forecast position
\(h\), define
\[
\widehat\mu_u
=\frac{1}{BM}\sum_{i=1}^{B}\sum_{h=1}^{M}u_{i,h},
\]
and
\[
\widehat\sigma_u
=
\left[
\frac{1}{BM}\sum_{i=1}^{B}\sum_{h=1}^{M}
(u_{i,h}-\widehat\mu_u)^2
\right]^{1/2}.
\]
The implemented normalization is
\begin{equation}
\operatorname{Cal}_u(u_{i,h})
=
(1-\lambda_u)u_{i,h}
+\lambda_u
\left[
\mu_u^\star
+
\frac{\sigma_u^\star}{\widehat\sigma_u+\varepsilon_{\mathrm{num}}}
(u_{i,h}-\widehat\mu_u)
\right],
\label{eq:metric-calibration}
\end{equation}
where \(\mu_u^\star\) and \(\sigma_u^\star\) are estimated from validation
data. The calibration strength and application rules are fixed before test
evaluation.

The normalization statistics are computed jointly over the current evaluation
batch and horizon, making this a batch-level test-time normalization with
validation-derived targets. For multiple channels, the implementation applies
\(A_\gamma=A_{\mathrm{imb}}\circ A_{\mathrm{depth}}\circ
A_{\mathrm{spread}}\). Spread calibration reconstructs quote offsets relative
to the calibrated spread. Each enabled operator estimates moments from the
individual action or no-action branch rather than fitting one affine map to an
entire paired set. If calibration would mechanically overwrite a measured
response such as spread widening or depth depletion, that response must be
evaluated before calibration. Because the operator uses current-batch
statistics and can mechanically overwrite a targeted moment, it is an
output-processing component rather than evidence of learned realism.

\subsection{Complete Public-Data Action Objective}
\label{app:action-objective}

The endpoint approximations in Eq.~\eqref{eq:endpoint-approximation} are
composed in the same order used by the implementation. In particular,
\begin{align}
\widehat B_\varnothing
&=
\mathcal C_0
\left(
\mu_\phi(c_t)+\eta_{\mathrm{res}}\widehat R_\varnothing;c_t
\right),
\nonumber\\
\widehat Y_a^{\mathrm{model}}
&=
\mathcal C_1
\left(
\widehat B_\varnothing
+\eta_{\mathrm{res}}
\left[
\widehat R_a-\widehat R_\varnothing
\right];c_t
\right).
\label{eq:training-rollout}
\end{align}
The action constraints use the dataset-specific coordinate map
\begin{equation}
\begin{aligned}
\widehat Y_a^{\mathrm{loss}}
&=Q_{\mathrm{loss}}(\widehat Y_a^{\mathrm{model}}),\\
Q_{\mathrm{loss}}
&=
\begin{cases}
\operatorname{Id}, & \text{LOBench and FI-2010 base stage},\\
T^{-1}, & \text{FI-2010 fine-tuning}.
\end{cases}
\end{aligned}
\label{eq:loss-coordinate-map}
\end{equation}
Neither the final projection \(P_\Omega\) nor optional calibration
\(A_\gamma\) is applied inside \(\mathcal L_{\mathrm{action}}\); action-grid
validity is penalized separately by \(\mathcal L_{\mathrm{valid}}\).

We retain the action names in \(\mathcal A_{\mathrm{LOB}}\) from
Appendix~\ref{app:lob-context-action} without introducing additional
abbreviations. For training example \(i\), action \(a\), and response channel
\(u\in\{m,s,d\}\), define the sample-level response path
\[
\widehat\Delta_{u,i}^{\mathrm{loss}}(a,h)
=u_h(\widehat Y_{a,i}^{\mathrm{loss}})
-u_h(\widehat Y_{\varnothing,i}^{\mathrm{loss}}).
\]
Define the terminal and horizon-average responses
\[
\begin{aligned}
\widehat\Delta_{m,i}^{\mathrm{term}}(a)
&:=\widehat\Delta_{m,i}^{\mathrm{loss}}(a,M),\\
\widehat\Delta_{u,i}^{\mathrm{avg}}(a)
&:=\frac{1}{M}\sum_{h=1}^{M}
\widehat\Delta_{u,i}^{\mathrm{loss}}(a,h),
\quad u\in\{s,d\}.
\end{aligned}
\]
Expectations below average over the training-example index \(i\), and over
\(h\) where shown. We write
\(\ell_{\mathrm{SL1}}(x,y)
:=\operatorname{Mean}[\operatorname{SmoothL1}(x-y)]\), where the mean is
taken over all represented indices.
In addition to the
terminal direction and monotonicity terms in
Eqs.~\eqref{eq:direction-loss}--\eqref{eq:monotonicity-loss}, the
implementation uses
\begin{align}
\mathcal L_{\mathrm{path}}
={}&\mathbb E_{i,h}\Bigl[
[\kappa-\widehat\Delta_{m,i}^{\mathrm{loss}}
(a_{\mathrm B}^{\mathrm{large}},h)]_+ \nonumber\\
&+[\kappa-\widehat\Delta_{m,i}^{\mathrm{loss}}
(a_{\mathrm B}^{\mathrm{small}},h)]_+ \nonumber\\
&+[\kappa+\widehat\Delta_{m,i}^{\mathrm{loss}}
(a_{\mathrm S}^{\mathrm{large}},h)]_+ \nonumber\\
&+[\kappa+\widehat\Delta_{m,i}^{\mathrm{loss}}
(a_{\mathrm S}^{\mathrm{small}},h)]_+\Bigr],\\
\mathcal L_{\mathrm{spread}}
={}&\mathbb E_i\Bigl[
[\kappa-\widehat\Delta_{s,i}^{\mathrm{avg}}
(a_{\mathrm B}^{\mathrm{large}})]_+ \nonumber\\
&+[\kappa-\widehat\Delta_{s,i}^{\mathrm{avg}}
(a_{\mathrm S}^{\mathrm{large}})]_+\Bigr],\\
\mathcal L_{\mathrm{depth}}
={}&\mathbb E_i\Bigl[
[\kappa+\widehat\Delta_{d,i}^{\mathrm{avg}}
(a_{\mathrm B}^{\mathrm{large}})]_+ \nonumber\\
&+[\kappa+\widehat\Delta_{d,i}^{\mathrm{avg}}
(a_{\mathrm S}^{\mathrm{large}})]_+\Bigr].
\end{align}

Let \(\tau_{\mathrm{small}}^m,\tau_{\mathrm{large}}^m,\tau^s,\tau^d\) be the configured
small/large terminal-mid, spread-widening, and depth-depletion targets. The
reported target-magnitude term is
\begin{align}
\mathcal L_{\mathrm{target}}
={}&\ell_{\mathrm{SL1}}
(\widehat\Delta_{m,i}^{\mathrm{term}}(a_{\mathrm B}^{\mathrm{small}}),
\tau_{\mathrm{small}}^m)\nonumber\\
&+\ell_{\mathrm{SL1}}
(\widehat\Delta_{m,i}^{\mathrm{term}}(a_{\mathrm S}^{\mathrm{small}}),
-\tau_{\mathrm{small}}^m)\nonumber\\
&+\ell_{\mathrm{SL1}}
(\widehat\Delta_{m,i}^{\mathrm{term}}(a_{\mathrm B}^{\mathrm{large}}),
\tau_{\mathrm{large}}^m)\nonumber\\
&+\ell_{\mathrm{SL1}}
(\widehat\Delta_{m,i}^{\mathrm{term}}(a_{\mathrm S}^{\mathrm{large}}),
-\tau_{\mathrm{large}}^m)\nonumber\\
&+\ell_{\mathrm{SL1}}
(\widehat\Delta_{s,i}^{\mathrm{avg}}(a_{\mathrm B}^{\mathrm{large}}),
\tau^s)\nonumber\\
&+\ell_{\mathrm{SL1}}
(\widehat\Delta_{s,i}^{\mathrm{avg}}(a_{\mathrm S}^{\mathrm{large}}),
\tau^s)\nonumber\\
&+\ell_{\mathrm{SL1}}
(\widehat\Delta_{d,i}^{\mathrm{avg}}(a_{\mathrm B}^{\mathrm{large}}),
-|\tau^d|)\nonumber\\
&+\ell_{\mathrm{SL1}}
(\widehat\Delta_{d,i}^{\mathrm{avg}}(a_{\mathrm S}^{\mathrm{large}}),
-|\tau^d|).
\end{align}
For the positive passive targets used in both reported configurations,
\begin{align}
\mathcal L_{\mathrm{limit}}
={}&\ell_{\mathrm{SL1}}
(\widehat\Delta_{m,i}^{\mathrm{term}}(a_{\mathrm{LB}}),\tau_L^m)
+\ell_{\mathrm{SL1}}
(\widehat\Delta_{m,i}^{\mathrm{term}}(a_{\mathrm{LS}}),-\tau_L^m)
\nonumber\\
&+\ell_{\mathrm{SL1}}
(\widehat\Delta_{d,i}^{\mathrm{avg}}(a_{\mathrm{LB}}),\tau_L^d)
+\ell_{\mathrm{SL1}}
(\widehat\Delta_{d,i}^{\mathrm{avg}}(a_{\mathrm{LS}}),\tau_L^d)
\nonumber\\
&+\ell_{\mathrm{SL1}}
(\widehat\Delta_{s,i}^{\mathrm{avg}}(a_{\mathrm{LB}}),-|\tau_L^s|)
+\ell_{\mathrm{SL1}}
(\widehat\Delta_{s,i}^{\mathrm{avg}}(a_{\mathrm{LS}}),-|\tau_L^s|),\\
\mathcal L_{\mathrm{sym}}
={}&\mathbb E_i\Bigl[
|\widehat\Delta_{m,i}^{\mathrm{term}}(a_{\mathrm B}^{\mathrm{large}})
+\widehat\Delta_{m,i}^{\mathrm{term}}(a_{\mathrm S}^{\mathrm{large}})|
\nonumber\\
&+|\widehat\Delta_{m,i}^{\mathrm{term}}(a_{\mathrm B}^{\mathrm{small}})
+\widehat\Delta_{m,i}^{\mathrm{term}}(a_{\mathrm S}^{\mathrm{small}})|
\Bigr].
\end{align}
The code also supports hinge fallbacks when a passive mid or depth target is
zero; those fallbacks are not active in the reported configurations.

Combining these terms with the unit-weight direction and monotonicity losses
from Eqs.~\eqref{eq:direction-loss}--\eqref{eq:monotonicity-loss} gives
\begin{equation}
\begin{aligned}
\mathcal L_{\mathrm{action}}
={}&
\mathcal L_{\mathrm{dir}}+\mathcal L_{\mathrm{mono}}
+w_{\mathrm{path}}\mathcal L_{\mathrm{path}}
+w_s\mathcal L_{\mathrm{spread}}
+w_d\mathcal L_{\mathrm{depth}}\\
&+w_{\mathrm{target}}\mathcal L_{\mathrm{target}}
+w_{\mathrm{limit}}\mathcal L_{\mathrm{limit}}
+w_{\mathrm{sym}}\mathcal L_{\mathrm{sym}}.
\end{aligned}
\label{eq:action-loss}
\end{equation}
Its outer weight is \(\lambda_{\mathrm{action}}\) in
Eq.~\eqref{eq:full-objective}; Table~\ref{tab:action-objective-settings}
reports all active dataset-specific values and targets.

\begin{table*}[t]
\centering
\scriptsize
\caption{Effective public-data action-objective settings after composing the
reported configuration overrides; FI-2010 rows separate the base and
fine-tuning phases. Targets use the coordinates induced by
\(Q_{\mathrm{loss}}\): FI-2010 base-stage targets are in model coordinates,
whereas fine-tuning targets are in released DecPre coordinates. Values are not
comparable across datasets. \(w_{\mathrm{target}}\) is named
\texttt{calibration\_weight} in code but is a training target term, not the
optional evaluation operator \(A_\gamma\).}
\label{tab:action-objective-settings}
\resizebox{\textwidth}{!}{
\begin{tabular}{lrrrrrrrrrrrrrr}
\toprule
Dataset & \(\lambda_{\mathrm{action}}\) & \(\kappa\) & \(w_{\mathrm{path}}\) & \(w_s\) & \(w_d\) & \(w_{\mathrm{target}}\) & \(w_{\mathrm{limit}}\) & \(w_{\mathrm{sym}}\) & \(\tau_{\mathrm{small}}^m\) & \(\tau_{\mathrm{large}}^m\) & \(\tau^s\) & \(\tau^d\) & \(\tau_L^m\) & \((\tau_L^d,\tau_L^s)\) \\
\midrule
LOBench & .12 & .005 & .25 & .20 & .35 & .35 & .50 & .02 & .04 & .16 & .025 & .08 & .022 & $(.045,.001)$ \\
FI-2010 base & .12 & .005 & .25 & .20 & .35 & .35 & .50 & .02 & .004 & .016 & $6\mathrm{e}{-6}$ & .0011 & .0022 & $(.00065,6\mathrm{e}{-7})$ \\
FI-2010 fine-tune & .12 & .0005 & .20 & .18 & .30 & .50 & .45 & .10 & .004 & .016 & $6\mathrm{e}{-6}$ & .0011 & .0022 & $(.00065,6\mathrm{e}{-7})$ \\
\bottomrule
\end{tabular}}
\end{table*}

Both public configurations use \(\eta_{\mathrm{res}}=0.03\). The configured
action multiplier is 1.10 during LOBench training and 0.60 in its reported
evaluation. FI-2010 uses 1.10 during pretraining, 3.50 during fine-tuning, and
3.62 in the reported evaluation. These are run-level configuration values;
the model does not switch automatically between train and evaluation scales.

\subsection{Composite Passive Losses and Training Protocol}
\label{app:training-protocol}

The complete objective used by the reported public configurations is
\begin{align}
\mathcal L
={}&
\lambda_{\mathrm{center}}\mathcal L_{\mathrm{center}}
+\lambda_{\mathrm{CFM}}\mathcal L_{\mathrm{CFM}}
\nonumber\\
&+\lambda_{\mathrm{action}}\mathcal L_{\mathrm{action}}
+\lambda_{\mathrm{act\text{-}vel}}\mathcal L_{\mathrm{act\text{-}vel}}
\nonumber\\
&+\lambda_{\mathrm{mid}}\mathcal L_{\mathrm{mid\text{-}path}}
+\lambda_{\mathrm{spread}}\mathcal L_{\mathrm{spread\text{-}path}}
\nonumber\\
&+\lambda_{\mathrm{valid}}\mathcal L_{\mathrm{valid}}
+\lambda_{\mathrm{mom}}\mathcal L_{\mathrm{mom}}.
\label{eq:full-objective}
\end{align}

Let \(\mathcal G(X)\) denote the configured weighted sum of mean squared
positive-part penalties for minimum spread, quote-side placement,
within-side ordering, and optional size nonnegativity, together with squared
best-spread inconsistency. For the six non-null actions
\(\mathcal A_{\mathrm{LOB}}^+:=\mathcal A_{\mathrm{LOB}}\setminus
\{a_\varnothing\}\), the implemented validity objective is
\begin{equation}
\mathcal L_{\mathrm{valid}}
=
\mathcal G(\widehat Y_\varnothing^{\mathrm{loss}})
+\frac{w_{\mathrm{valid}}^a}{|\mathcal A_{\mathrm{LOB}}^+|}
\sum_{a\in\mathcal A_{\mathrm{LOB}}^+}
\mathcal G(\widehat Y_a^{\mathrm{loss}}).
\label{eq:validity-loss}
\end{equation}
The action-grid term is omitted when \(w_{\mathrm{valid}}^a=0\).
Furthermore,
\begin{equation}
\mathcal L_{\mathrm{mom}}
=
\sum_{u\in\mathcal U_{\mathrm{mom}}}
w_u\,\ell_{\mathrm{SL1}}(\widehat u,u^\star).
\label{eq:moment-loss}
\end{equation}
Let
\begin{equation}
I^{\mathrm{loss}}_{i,h}
:=
\frac{
\sum_{k=1}^{K}q^b_{i,h,k}-\sum_{k=1}^{K}q^a_{i,h,k}
}{
\max\!\left\{
\sum_{k=1}^{K}q^b_{i,h,k}+\sum_{k=1}^{K}q^a_{i,h,k},
\varepsilon_{\mathrm{imb}}
\right\}
},
\qquad
\varepsilon_{\mathrm{imb}}=10^{-6},
\label{eq:training-imbalance}
\end{equation}
in the configured loss coordinates. This training statistic is distinct from
the absolute-denominator evaluation statistic \(I_h\) in
Appendix~\ref{app:evaluation-metrics}. The moment set is
\[
\begin{aligned}
\mathcal U_{\mathrm{mom}}
:=\{&\operatorname{Std}(m_{2:M}-m_{1:M-1}),
\operatorname{Mean}(s),\\
&\operatorname{Mean}(d),\operatorname{Std}(d),\\
&\operatorname{Mean}(I^{\mathrm{loss}}),
\operatorname{Std}(I^{\mathrm{loss}})\}.
\end{aligned}
\]
The quantities \(\widehat u\) and \(u^\star\) are generated and observed batch
statistics in the configured loss coordinates; zero component weights omit
the corresponding statistic. Standard deviations inside this loss use the
population convention over flattened batch--horizon entries.

The public LOB models use a 32-step Euler solver for both passive and
action-conditioned flows. Alternative numerical solvers are implemented but
are not used in the reported results. Several auxiliary-loss coefficients
have a configured start epoch and linear warmup, so a coefficient
\(\lambda_j\) in Eq.~\eqref{eq:full-objective} may denote an epoch-dependent
\(\lambda_j(e)\); the center and CFM coefficients remain fixed.
The implementation also supports optional component-wise or heteroscedastic
residual scaling, but both options are disabled in the reported public LOB
configurations.

The action-velocity term is an \(L_2\) penalty on the action-induced velocity
increment:
\begin{equation}
\mathcal L_{\mathrm{act\text{-}vel}}
=
\mathbb E
\left[
\left\|
v_a^{\theta,\psi}(\xi_\lambda,\lambda\mid c_t,a)
-v_\varnothing^\theta
(\xi_\lambda,\lambda\mid h_t^{\mathrm{base}})
\right\|_2^2
\right].
\label{eq:action-velocity-loss}
\end{equation}

The no-action mid-path term is a weighted composite loss. Let
\(\widehat m_{1:M}\) and \(m^\star_{1:M}\) be the generated passive and
observed future mid paths in the configured loss coordinates, and let \(m_0\)
be the last observed mid. Define
\[
\widehat d_h^m=\widehat m_h-m_0,
\qquad
d_h^{m,\star}=m_h^\star-m_0,
\]
and, for \(h=2,\ldots,M\),
\[
\widehat r_h=\widehat m_h-\widehat m_{h-1},
\qquad
r_h^\star=m_h^\star-m_{h-1}^\star.
\]
Using \(\ell_{\mathrm{SL1}}\) defined above, the implemented objective is
\begin{align}
\mathcal L_{\mathrm{mid\text{-}path}}
={}&
w_{\mathrm{path}}^m
\ell_{\mathrm{SL1}}(\widehat d_{1:M}^m,d_{1:M}^{m,\star})
+w_{\mathrm{term}}^m
\ell_{\mathrm{SL1}}(\widehat d_M^m,d_M^{m,\star})
\nonumber\\
&+w_{\mathrm{return}}^m
\ell_{\mathrm{SL1}}(\widehat r_{2:M},r_{2:M}^\star)
+w_{\mathrm{level}}^m
\ell_{\mathrm{SL1}}(\widehat m_{1:M},m_{1:M}^\star).
\label{eq:mid-path-loss}
\end{align}
The optional level term has zero weight in the reported configurations.

FI-2010 additionally enables a spread-path objective. Let
\(\widehat s_{1:M}\) and \(s^\star_{1:M}\) denote the generated and observed
spread paths, let \(s_0\) be the last observed spread, and define
\[
\widehat d_h^s=\widehat s_h-s_0,
\qquad
d_h^{s,\star}=s_h^\star-s_0.
\]
With \(\langle\cdot\rangle\) denoting the joint batch-and-horizon mean,
\begin{align}
\mathcal L_{\mathrm{spread\text{-}path}}
={}&
w_{\mathrm{path}}^s
\ell_{\mathrm{SL1}}(\widehat s_{1:M},s_{1:M}^\star)
+w_{\mathrm{term}}^s
\ell_{\mathrm{SL1}}(\widehat s_M,s_M^\star)
\nonumber\\
&+w_{\mathrm{mean}}^s
\ell_{\mathrm{SL1}}(\langle\widehat s\rangle,\langle s^\star\rangle)
+w_{\mathrm{delta}}^s
\ell_{\mathrm{SL1}}(\widehat d_{1:M}^s,d_{1:M}^{s,\star}).
\label{eq:spread-path-loss}
\end{align}
Its coefficient is zero when the objective is disabled. All component weights
are specified by the dataset configuration; the complete action-objective
weights and targets are in Table~\ref{tab:action-objective-settings}.

Validity and moment losses operate on composed or structurally processed
trajectories, rather than an unprocessed decoder tensor. Passive mid-path,
spread-path, validity, and moment terms are evaluated before the terminal-mid
anchor; action-grid objectives and final paired inference include the anchor.
The action-velocity penalty uses the observational action stored in each batch.
Both public datasets assign no action to those observational samples, so the
gate makes this term identically zero in the reported runs.

Action-grid, path, validity, and moment terms may update shared parameters even
though the residual target is stopped-gradient. The residual scale and
evaluation-time action multiplier are fixed configuration values. The primary
comparison disables optional metric calibration while retaining model-side
anchors. Checkpoints are selected using
\(\mathcal L_{\mathrm{center}}+\mathcal L_{\mathrm{CFM}}\) with unit
validation weights; auxiliary losses affect optimization but not checkpoint
selection. The retained artifacts do not contain a complete candidate grid or
validation-selection record for the evaluation-time response multipliers, so
their magnitudes are not interpreted as estimated intervention effects.

\subsection{Inference Efficiency}
\label{app:efficiency}

Table~\ref{tab:efficiency} reports inference measurements at batch size 32 on
an NVIDIA RTX 4090. PAR-FM and matched joint CFM have nearly identical
parameter counts. PAR-FM is slower because it integrates the passive and
action-residual fields separately, but remains substantially faster than the
diffusion baseline.

\begin{table*}[t]
\centering
\small
\caption{Inference efficiency at batch size 32 on an NVIDIA RTX 4090.}
\label{tab:efficiency}
\resizebox{\textwidth}{!}{
\begin{tabular}{llrrrr}
\toprule
Dataset & Model & Parameters & Latency (ms/batch) $\downarrow$ & Trajectories/s $\uparrow$ & Peak memory (MiB) $\downarrow$ \\
\midrule
LOBench & Last-state persistence & 0 & 0.015 & 2,151,181.0 & 0.2 \\
& Transformer horizon decoder & 1,293,354 & 0.832 & 38,466.0 & 16.4 \\
& Causal autoregressive Transformer & 1,292,458 & 5.564 & 5,751.4 & 16.4 \\
& Diffusion Transformer & 1,382,058 & 134.143 & 238.6 & 16.9 \\
& Matched joint CFM & 3,795,950 & 38.114 & 839.6 & 27.2 \\
& PAR-FM (ours) & 3,797,032 & 88.267 & 362.5 & 26.2 \\
\midrule
FI-2010 & Last-state persistence & 0 & 0.016 & 2,032,747.7 & 0.6 \\
& Transformer horizon decoder & 1,295,402 & 0.822 & 38,938.2 & 19.1 \\
& Causal autoregressive Transformer & 1,293,482 & 10.622 & 3,012.6 & 19.1 \\
& Diffusion Transformer & 1,382,058 & 131.462 & 243.4 & 19.6 \\
& Matched joint CFM & 3,795,950 & 38.521 & 830.7 & 30.9 \\
& PAR-FM (ours) & 3,801,128 & 88.915 & 359.9 & 29.1 \\
\bottomrule
\end{tabular}
}
\end{table*}

\section{Additional Public-Data Analyses}
\label{app:additional-public-results}

\subsection{Public-Data Experimental Protocol}
\label{app:public-data-protocol}

The LOBench source is distributed as ``LOBench-A-share-processed.'' Each released source
is converted to a unified NPZ representation containing
history windows, future windows, regime vectors, and action features. LOBench
states remain in released normalized coordinates. For FI-2010, internal
standardization is inverted only to the released DecPre coordinates and does
not recover original currency or share units. Table~\ref{tab:dataset-config}
collects the resulting dimensions and primary splits.

\begin{table}[t]
\centering
\small
\caption{Dataset configuration used in the public-data experiments.}
\label{tab:dataset-config}
\begin{tabular}{lcccccc}
\toprule
Dataset & Windows & \(N\) & \(M\) & \(K\) & \(d\) & Split \\
\midrule
LOBench 20k & 19,977 & 16 & 8 & 10 & 42 & chron. 70/10/20 \\
FI-2010 CF7 & 310,134 & 32 & 16 & 10 & 42 & official; 10\% val \\
\bottomrule
\end{tabular}
\end{table}

LOBench assigns the first 70\% of windows to training, the next 10\% to
validation, and the final 20\% to test. FI-2010 uses the official CF7
train/test files and reserves the final 10\% of official-train windows for
validation. The complete test partitions contain 3,997 LOBench and 55,431
FI-2010 windows per seed; passive-realism and structural-validity metrics use
all of them. The primary in-grid response diagnostic instead uses the first
deterministic test batch per seed---32 LOBench or 64 FI-2010 contexts---and
eight shared-noise samples per action. The dense action sweep uses the separate
fixed subset specified in Appendix~\ref{app:action-extrapolation}. We use
\emph{window}, not \emph{independent trajectory}, because stride-one windows
overlap heavily. The six reported passive moment errors characterize the
complete configured output pipeline rather than the raw generator alone.

In the primary chronological protocol, windows are constructed before
splitting. Adjacent LOBench partitions therefore share 23 boundary snapshots,
and the FI-2010 train/validation partitions share 47; the official FI-2010 test
file is a separate source segment. The date-segmented LOBench robustness run
forbids cross-date windows and purges 23 window starts at each adjacent split
boundary, yielding 13,919/1,965/3,955 train/validation/test windows with no
raw-window overlap. Within the official FI-2010 training file, the corrected
composition control first forms the chronological 90/10 train/validation split
and then discards the first 47 validation candidates adjacent to the training
boundary. This yields 229,233 training, 25,423 validation, and 55,431 test
windows; the official test remains an untouched, separate segment. The
distributed FI-2010
representation does not retain the day/stock boundary metadata needed for an
internal day-level purge. Appendix~\ref{app:purged-robustness} reports the
LOBench full-test check; primary window-level intervals remain descriptive.

The complete public-data action vocabulary, in-grid sizes, limit offsets, and
dense diagnostic grid appear in Appendix~\ref{app:lob-context-action}. All
alternative actions for a history and regime share the same stochastic seed
and are differenced against the corresponding no-action branch. Because the
public datasets contain no randomized outcomes for these injected actions,
these comparisons diagnose the configured model response rather than identify
market intervention effects.

The non-learned comparators are last-state persistence and historical
continuation sampling. For the latter, passive
evaluation samples an unmatched continuation from the training-window pool for
each held-out history; it is not the observed future of that test context. The
sampled continuation is held fixed across alternative actions, giving zero
paired response. Last-state persistence is also deterministic and
non-interactive. The learned sequence controls are a non-autoregressive
Transformer horizon decoder, a causal autoregressive Transformer, and a
DDPM-style diffusion Transformer \cite{hoDenoisingDiffusionProbabilistic2020}.
They see only the observational no-action token during
training, so nonzero-action outputs are out-of-support negative controls. We
evaluate their raw outputs and variants followed by the common structural
projection; complete raw/projected validity results are in
Appendix~\ref{app:complete-validity}.

The parameter-matched joint conditional flow model uses the same epoch budget
as PAR-FM and receives generic action-grid response and validity losses, but it
does not share every PAR-FM passive/path/moment objective or model-side anchor.
It is therefore a capacity/budget-matched interactive baseline rather than an
objective-matched factorization ablation. The separate direct-endpoint control
uses the same PAR-FM architecture, losses, anchors, schedule, and seeds as its
paired-difference control counterpart, with 3,797,032 parameters for LOBench
and 3,801,128 for FI-2010. Only the final action composition differs; both arms
disable terminal-mid anchoring and metric calibration. The comparison covers
LOBench, purged LOBench, and FI-2010.

Unless otherwise stated, learned models use seeds \(\{7,11,23\}\). Sequence
baseline checkpoints are selected by their validation objective; PAR-FM uses
\(\mathcal L_{\mathrm{center}}+\mathcal L_{\mathrm{CFM}}\) with unit validation
weights. For the corrected FI-2010 composition control, checkpoint validation
averages this base objective over the first 128 deterministic validation
minibatches (8,192 windows). Both arms use the same rule; their two-epoch
fine-tuning stage starts from the corresponding latest base checkpoint and is
capped at 512 training minibatches per epoch. Tables report across-seed means
and sample standard deviations. The
primary PAR-FM evaluation disables optional metric calibration \(A_\gamma\)
but retains frozen generator-side anchors: terminal mid in both datasets;
return volatility, liquidity, and top-depth standard deviation for LOBench;
and return volatility plus spread for FI-2010. Some anchors use current-batch
statistics. The locked evaluation response scales are 0.60 and 3.62,
respectively; their training settings and full objective configuration are in
Appendices~\ref{app:action-objective} and~\ref{app:training-protocol}. The
retained artifacts do not include a complete validation candidate table for
these evaluation scales, so they are not described as validation-selected and
their response magnitudes are not interpreted as empirical effects.

The exact ABIDES branching, selection, and confirmation protocol is in
Appendix~\ref{app:abides-audit}. The unseen-action update masks, context
budgets, checkpoint selection, and fresh confirmation protocol are in
Appendix~\ref{app:adaptation-audit}.

\subsection{Public-Data Evaluation Metrics}
\label{app:evaluation-metrics}

\paragraph{Passive realism.}
For a forecast trajectory \(Y\), define within-forecast mid-price returns for
\(h=2,\ldots,M\) and top-of-book depth for \(h=1,\ldots,M\) by
\[
r_h=m_h-m_{h-1},
\qquad
d_h=q^b_{h,1}+q^a_{h,1},
\]
and define order-book imbalance for \(h=1,\ldots,M\) by
\[
I_h=
\frac{
\sum_{k=1}^K q^b_{h,k}-\sum_{k=1}^K q^a_{h,k}
}{
\sum_{k=1}^K \lvert q^b_{h,k}\rvert+
\sum_{k=1}^K \lvert q^a_{h,k}\rvert+
\varepsilon_{\mathrm{num}}
}.
\]
The absolute-size denominator remains defined for signed standardized size
channels. For each statistic, we compare generated and real means or standard
deviations. For example,
\[
E_{\mathrm{return}}
=
\left|\operatorname{Std}(\widehat r)-\operatorname{Std}(r)\right|,
\qquad
E_{\mathrm{spread}}
=
\left|\operatorname{Mean}(\widehat s)-\operatorname{Mean}(s)\right|.
\]
We analogously report top-depth mean error, top-depth standard-deviation error,
imbalance mean error, and imbalance standard-deviation error. All six errors
are lower-is-better and measure aggregate-moment agreement only.

\paragraph{Structural validity.}
The minimum-spread violation rate is
\[
V_{\mathrm{spread}}
=
\mathbb E\!\left[\mathbf 1\{s_h<s_{\min}\}\right].
\]
Quote-side violations are
\[
V_{\mathrm{bid}}
=
\mathbb E\!\left[\mathbf 1\!\left\{\delta^b_{h,k}>-\frac{s_h}{2}\right\}\right],
\qquad
V_{\mathrm{ask}}
=
\mathbb E\!\left[\mathbf 1\!\left\{\delta^a_{h,k}<\frac{s_h}{2}\right\}\right],
\]
and within-side ordering violations are
\[
\begin{aligned}
V_{\mathrm{bid\text{-}ord}}
&=
\mathbb E\!\left[\mathbf 1\{\delta^b_{h,k+1}>\delta^b_{h,k}\}\right],
\\
V_{\mathrm{ask\text{-}ord}}
&=
\mathbb E\!\left[\mathbf 1\{\delta^a_{h,k+1}<\delta^a_{h,k}\}\right].
\end{aligned}
\]
These expectations average over evaluated trajectories and
\(h=1,\ldots,M\); quote-side rates additionally average over
\(k=1,\ldots,K\), whereas ordering rates average over
\(k=1,\ldots,K-1\).
We report
\[
\begin{aligned}
V_{\mathrm{quote}}&=\max(V_{\mathrm{bid}},V_{\mathrm{ask}}),\\
V_{\mathrm{ord}}&=\max(V_{\mathrm{bid\text{-}ord}},
V_{\mathrm{ask\text{-}ord}})
\end{aligned}
\]
in the main table. Best-spread consistency is
defined in Appendix~\ref{app:lob-context-action}, and all seven component
metrics are reported in Appendix~\ref{app:complete-validity}. These geometric
checks do not establish nonnegative physical sizes, tick/lot compliance,
matching validity, or complete exchange feasibility.

\paragraph{Paired action responsiveness.}
The response functionals in Appendix~\ref{app:lob-context-action} yield
\[
\overline\Delta_m^{\mathrm{proj}}(a)
=
\mathbb E_{c_t,\epsilon}\!\left[
m_M(Y_a^{\mathrm{proj}})-m_M(Y_\varnothing^{\mathrm{proj}})
\right],
\]
\[
\overline\Delta_s^{\mathrm{proj}}(a)
=
\mathbb E_{c_t,\epsilon}\!\left[
\frac{1}{M}\sum_{h=1}^{M}
\bigl(s_h(Y_a^{\mathrm{proj}})-s_h(Y_\varnothing^{\mathrm{proj}})\bigr)
\right],
\]
\[
\overline\Delta_d^{\mathrm{proj}}(a)
=
\mathbb E_{c_t,\epsilon}\!\left[
\frac{1}{M}\sum_{h=1}^{M}
\bigl(d_h(Y_a^{\mathrm{proj}})-d_h(Y_\varnothing^{\mathrm{proj}})\bigr)
\right].
\]
The prescribed large market-order signs are
\[
\overline\Delta_m^{\mathrm{proj}}(a_{\mathrm B}^{\mathrm{large}})>0,
\qquad
\overline\Delta_m^{\mathrm{proj}}(a_{\mathrm S}^{\mathrm{large}})<0.
\]
Size monotonicity requires
\[
\overline\Delta_m^{\mathrm{proj}}(a_{\mathrm B}^{\mathrm{large}})>
\overline\Delta_m^{\mathrm{proj}}(a_{\mathrm B}^{\mathrm{small}}),
\qquad
\overline\Delta_m^{\mathrm{proj}}(a_{\mathrm S}^{\mathrm{large}})<
\overline\Delta_m^{\mathrm{proj}}(a_{\mathrm S}^{\mathrm{small}}).
\]
For each seed, buy and sell monotonicity are binary indicators after averaging
over evaluated contexts and shared-noise samples; they are not fractions of
individually monotone contexts. On public data, all response metrics test the
configured constraints rather than effect magnitude against paired observed
interventions.

\subsection{Paired Model-Response Diagnostics}
\label{sec:responsiveness-results}

Table~\ref{tab:main-response-validity} reports the public-data response
diagnostic once, on the fixed first test batch described in the setup. For each
history and regime, every action-grid rollout uses the same initial noise as
the corresponding no-action rollout. Large market buys have positive aggregate
terminal-mid response and large market sells have negative response on both
datasets. The reported monotonicity value of one means that, for each seed,
the context-and-noise averaged large-order response is ordered beyond the
small-order response. It does not mean that every individual context is
monotone. Response magnitudes are in dataset-specific released coordinates and
must not be compared numerically across the two datasets.

These checks verify satisfaction of prescribed model constraints, not the
economic accuracy or causal effect of an order. Historical continuation sampling and
last-state persistence are non-interactive. The learned sequence baselines see
only no-action observational futures during training, so their outputs under
nonzero actions are out-of-support negative controls rather than fair
action-supervised competitors.

Shared noise removes differences caused solely by independent random draws and
defines PAR-FM's paired residual. This construction does not, by itself,
guarantee lower estimator variance for every response functional.

\subsection{Dense Action-Axis Diagnostics}
\label{app:action-extrapolation}

The in-grid experiment above uses the small and large actions that also appear
in the training objective. We therefore run a separate dense action sweep to
test behavior between and beyond those values. Market-order sizes are 0.10,
0.25, 0.40, 0.60, 0.75, 0.90, and 1.10, where 0.25 and 0.90 are the
training-grid sizes. Passive limit-order offsets are 0, 0.5, 1, 2, and 3,
where offset 1 is in-grid. The sweep evaluates horizons 1, 2, 4, and 8 on
LOBench and additionally horizon 16 on FI-2010, both globally and within
liquidity and imbalance quartiles. Action and no-action rollouts remain paired
by history and noise. Each seed uses eight test batches---32 contexts per batch
for LOBench and 64 for FI-2010---and eight rollouts per action and context.
Thus the diagnostic covers 256 and 512 overlapping test windows per seed,
respectively, rather than the complete test partitions.

For each side, we orient terminal-mid response so that the prescribed
direction is positive. Direction accuracy is the fraction of tested
actions with positive oriented response. Adjacent monotonicity is the fraction
of consecutive action values ordered as expected. We also report
\(\rho_{\mathrm{axis}}\), the correlation of oriented response with market
size, or with negative quote offset for passive limit orders, for which impact
should decay as the order is placed farther from the same-side best quote.

\begin{table}[t]
\centering
\small
\caption{Dense action-sweep diagnostics (mean $\pm$ sample standard deviation
over three seeds). Dir. is direction accuracy, Adj. is adjacent expected
monotonicity, and \(\rho_{\mathrm{axis}}\) measures size growth for market
orders or offset decay for passive limit orders.}
\label{tab:action-extrapolation}
\resizebox{\columnwidth}{!}{
\begin{tabular}{lllccc}
\toprule
Dataset & Family & Side
& Dir. $\uparrow$
& Adj. $\uparrow$
& $\rho_{\mathrm{axis}}\uparrow$ \\
\midrule
LOBench & Market & Buy  & $1.000\pm0$ & $1.000\pm0$ & $0.998\pm0.001$ \\
LOBench & Market & Sell & $1.000\pm0$ & $1.000\pm0$ & $0.998\pm0.001$ \\
LOBench & Limit  & Buy  & $1.000\pm0$ & $1.000\pm0$ & $0.945\pm0.011$ \\
LOBench & Limit  & Sell & $1.000\pm0$ & $1.000\pm0$ & $0.959\pm0.009$ \\
FI-2010 & Market & Buy  & $1.000\pm0$ & $1.000\pm0$ & $0.998\pm0.003$ \\
FI-2010 & Market & Sell & $1.000\pm0$ & $1.000\pm0$ & $0.996\pm0.005$ \\
FI-2010 & Limit  & Buy  & $1.000\pm0$ & $1.000\pm0$ & $0.875\pm0.033$ \\
FI-2010 & Limit  & Sell & $1.000\pm0$ & $1.000\pm0$ & $0.914\pm0.037$ \\
\bottomrule
\end{tabular}
}
\end{table}

Direction accuracy is one for every dataset, action family, side, and seed.
Adjacent monotonicity is also one in all 24
dataset--seed--family--side groups. Market-order correlations range from 0.996
to 0.998, while limit-order offset-decay correlations range from 0.875 to
0.959. These results show smooth, directionally consistent behavior of the
configured mapping over the tested inputs and conditioning strata. They are
not an independent test of effect accuracy or generalization: the action gate
itself scales with \(\rho\), and sign and size ordering enter the training
objective. Real-order intervention outcomes are absent from the public
datasets.

\subsection{Time-Stratified and Block-Aware Response Audit}
\label{app:time-block-response}

To test whether the fixed-batch response conclusions depend on one local test
slice, we select 2,048 contexts per seed by taking 256 centered contexts from
each of eight chronological test strata. The same context IDs are reused for
both models and all three training seeds. The LOBench arm uses the 3,955-window
boundary-purged test partition and its purged PAR-FM/joint checkpoints; the
FI-2010 arm uses the untouched official test segment after corrected
train/validation preparation. For each context we evaluate market buy and sell
actions at sizes
\(\{0.10,0.25,0.40,0.60,0.75,0.90,1.10\}\), using eight stochastic draws with
noise shared across actions and models. Every model, side, and seed attains
1.000 context-action sign rate and 1.000 context-level adjacent monotonicity;
the corresponding aggregate rates are also 1.000 in every temporal stratum.
These are constraint-behavior diagnostics, not intervention-accuracy results.

For each model, the conditional-noise statistic averages the within-context
population standard deviation across noise draws over contexts and actions.
The response-SE statistic first takes, for each action, the sample standard
deviation of context-level mean responses divided by the square root of the
context count, then averages over actions. Relative versions divide these
statistics by the mean absolute response on the same contexts and actions. We
resample the three training seeds in an outer loop and moving contiguous blocks
within each fixed time-stratum/source-segment group in an inner loop, ordered by
window start. Table~\ref{tab:time-block-response} gives 2.5th--97.5th percentile
sensitivity intervals from 5,000 replicates at block lengths 64 and 128. They
are not formal time-series confidence intervals.

\begin{table*}[t]
\centering
\scriptsize
\caption{Time-stratified response audit. Values average per-seed statistics over
three seeds and 2,048 contexts per seed; \(\Delta=\text{left}-\text{right}\), so
negative values favor the left model for lower-is-better statistics. B64 and
B128 are moving-block percentile sensitivity intervals. Purged LOBench compares
the primary-family PAR-FM and matched joint architectures and does not isolate
factorization; FI-2010 is the objective-matched paired-difference/direct-endpoint
comparison.}
\label{tab:time-block-response}
\resizebox{\textwidth}{!}{
\begin{tabular}{lllrrrrr}
\toprule
Dataset & Left / right & Statistic & Left & Right & \(\Delta\) & B64 interval & B128 interval \\
\midrule
LOBench purged & PAR-FM / joint & Abs. noise
& $4.557\mathrm{e}{-3}$ & $1.606\mathrm{e}{-2}$ & $-1.150\mathrm{e}{-2}$
& $[-1.291\mathrm{e}{-2},-8.988\mathrm{e}{-3}]$
& $[-1.283\mathrm{e}{-2},-9.325\mathrm{e}{-3}]$ \\
& & Response SE
& $6.202\mathrm{e}{-5}$ & $2.745\mathrm{e}{-3}$ & $-2.683\mathrm{e}{-3}$
& $[-3.233\mathrm{e}{-3},-2.115\mathrm{e}{-3}]$
& $[-3.205\mathrm{e}{-3},-2.054\mathrm{e}{-3}]$ \\
& & Relative noise
& $4.362\mathrm{e}{-2}$ & $2.511\mathrm{e}{-2}$ & $1.850\mathrm{e}{-2}$
& $[1.731\mathrm{e}{-2},2.071\mathrm{e}{-2}]$
& $[1.698\mathrm{e}{-2},2.060\mathrm{e}{-2}]$ \\
& & Relative response SE
& $5.971\mathrm{e}{-4}$ & $4.283\mathrm{e}{-3}$ & $-3.686\mathrm{e}{-3}$
& $[-4.216\mathrm{e}{-3},-3.331\mathrm{e}{-3}]$
& $[-4.155\mathrm{e}{-3},-3.224\mathrm{e}{-3}]$ \\
\midrule
FI-2010 & Paired / direct & Abs. noise
& $5.311\mathrm{e}{-4}$ & $8.190\mathrm{e}{-4}$ & $-2.879\mathrm{e}{-4}$
& $[-3.430\mathrm{e}{-4},-2.360\mathrm{e}{-4}]$
& $[-3.421\mathrm{e}{-4},-2.351\mathrm{e}{-4}]$ \\
& & Response SE
& $8.389\mathrm{e}{-6}$ & $2.773\mathrm{e}{-5}$ & $-1.934\mathrm{e}{-5}$
& $[-4.267\mathrm{e}{-5},-4.594\mathrm{e}{-6}]$
& $[-4.263\mathrm{e}{-5},-4.654\mathrm{e}{-6}]$ \\
& & Relative noise
& $3.216\mathrm{e}{-2}$ & $3.409\mathrm{e}{-2}$ & $-1.929\mathrm{e}{-3}$
& $[-4.384\mathrm{e}{-3},1.380\mathrm{e}{-3}]$
& $[-4.343\mathrm{e}{-3},1.440\mathrm{e}{-3}]$ \\
& & Relative response SE
& $5.444\mathrm{e}{-4}$ & $1.059\mathrm{e}{-3}$ & $-5.146\mathrm{e}{-4}$
& $[-9.450\mathrm{e}{-4},-3.066\mathrm{e}{-5}]$
& $[-9.433\mathrm{e}{-4},-3.318\mathrm{e}{-5}]$ \\
\bottomrule
\end{tabular}
}
\end{table*}

For FI-2010, paired difference has lower absolute noise, absolute response SE,
and relative response SE under both block lengths, while the relative-noise
intervals include zero. For LOBench, PAR-FM has lower absolute noise and
response SE but higher noise relative to response magnitude. The latter is a
response-scale trade-off, not evidence that either primary architecture is
uniformly less noisy.

\subsection{Purged-Split Robustness}
\label{app:purged-robustness}

Table~\ref{tab:purged-robustness} compares the factorized control before and
after date segmentation and boundary purging. The purged test set retains
3,955 windows. All selected validity violations remain zero, and buy/sell
direction and size monotonicity remain perfect. Moment errors move in both
directions, with no collapse after overlap removal.

\begin{table*}[t]
\centering
\scriptsize
\caption{LOBench purged-split robustness for the objective-matched paired-
difference model (mean $\pm$ sample standard deviation over three seeds;
lower is better). The purged pipeline removes cross-date windows and 23
overlapping window starts at each adjacent split boundary.}
\label{tab:purged-robustness}
\resizebox{\textwidth}{!}{
\begin{tabular}{lccccccc}
\toprule
Split & Test windows & Return std. & Spread mean & Depth mean & Depth std. & Imb. mean & Imb. std. \\
\midrule
Original
& 3,997
& $3.522\mathrm{e}{-4}\!\pm\!1.478\mathrm{e}{-6}$
& $1.465\mathrm{e}{-3}\!\pm\!4.523\mathrm{e}{-5}$
& $7.035\mathrm{e}{-4}\!\pm\!0$
& $3.847\mathrm{e}{-1}\!\pm\!1.721\mathrm{e}{-8}$
& $3.111\mathrm{e}{-2}\!\pm\!5.382\mathrm{e}{-3}$
& $4.962\mathrm{e}{-2}\!\pm\!3.789\mathrm{e}{-3}$ \\
Date-segmented + purged
& 3,955
& $3.477\mathrm{e}{-4}\!\pm\!3.767\mathrm{e}{-7}$
& $1.430\mathrm{e}{-3}\!\pm\!1.147\mathrm{e}{-4}$
& $2.846\mathrm{e}{-3}\!\pm\!0$
& $3.845\mathrm{e}{-1}\!\pm\!1.721\mathrm{e}{-8}$
& $2.665\mathrm{e}{-2}\!\pm\!1.217\mathrm{e}{-2}$
& $5.228\mathrm{e}{-2}\!\pm\!1.038\mathrm{e}{-2}$ \\
\bottomrule
\end{tabular}
}
\end{table*}

Large-buy and large-sell responses are respectively
$0.316\pm0.038$ and $-0.337\pm0.061$ on the original split, versus
$0.331\pm0.009$ and $-0.356\pm0.019$ after purging. These magnitudes remain
model diagnostics rather than empirical market effects.

A separate protocol-locked reevaluation of the primary PAR-FM configuration
(evaluation response scale 0.60) uses all 3,955 purged LOBench windows for
passive realism and structural validity. On its fixed 32-context response
subset, large-buy and large-sell responses are
$0.1605\pm0.0098$ and $-0.1772\pm0.0128$ (mean \(\pm\) sample standard
deviation over three seeds), with buy/sell size monotonicity of 1.000. The
full-test selected minimum-spread, quote-side, level-ordering, and best-spread
consistency violations are zero. This corroborates the original-split response
direction. It is a different configuration from the factorization control
above, so their response magnitudes are not compared.

\subsection{Hierarchical Paired Bootstrap}
\label{app:paired-bootstrap}

We compare PAR-FM with the parameter-matched joint CFM using paired per-window
absolute errors. For each of 5,000 bootstrap replicates, we resample the three
seeds and then resample paired windows within each selected seed.
Table~\ref{tab:paired-bootstrap} reports
\(\Delta=E_{\mathrm{PAR\text{-}FM}}-E_{\mathrm{joint}}\), so a negative value
gives PAR-FM the lower error in that replicate. LOBench uses all 3,997 test
windows per seed and FI-2010 uses all 55,431. Because stride-one windows
overlap and the resampling is not blocked by time or trading day, these
percentile intervals are descriptive sensitivity summaries, not formal
time-series confidence intervals. Terminal mid-price error is an additional
per-window target beyond the six aggregate path moments in the main table.
This passive-error estimand is distinct from the block-aware response audit in
Appendix~\ref{app:time-block-response}.

\begin{table*}[t]
\centering
\small
\caption{Descriptive hierarchical paired bootstrap for PAR-FM versus matched
joint CFM. Intervals are 2.5th--97.5th percentiles under seed-and-window IID
resampling; they do not account for overlapping-window dependence. The final
column is the fraction of bootstrap replicates with \(\Delta<0\).}
\label{tab:paired-bootstrap}
\setlength{\tabcolsep}{5pt}
\begin{tabular}{@{}llrrr@{}}
\toprule
Dataset & Error target & \(\Delta\) & 95\% interval & \(\widehat P_{\mathrm{boot}}(\Delta<0)\) \\
\midrule
LOBench & Terminal mid & $-0.2025$ & $[-0.2277,-0.1595]$ & $1.000$ \\
& Return std. & $-0.04923$ & $[-0.05460,-0.04550]$ & $1.000$ \\
& Spread mean & $-0.01729$ & $[-0.01902,-0.01452]$ & $1.000$ \\
& Top-depth mean & $-0.05280$ & $[-0.06436,-0.04129]$ & $1.000$ \\
& Top-depth std. & $0.00633$ & $[-0.00014,0.01135]$ & $0.0266$ \\
& Imbalance mean & $-0.02447$ & $[-0.03316,-0.01859]$ & $1.000$ \\
& Imbalance std. & $-0.00368$ & $[-0.00673,-0.00149]$ & $1.000$ \\
\midrule
FI-2010 & Terminal mid & $-0.00810$ & $[-0.00851,-0.00766]$ & $1.000$ \\
& Return std. & $-0.00194$ & $[-0.00215,-0.00182]$ & $1.000$ \\
& Spread mean & $2.99\mathrm{e}{-5}$ & $[2.15\mathrm{e}{-5},3.55\mathrm{e}{-5}]$ & $0.000$ \\
& Top-depth mean & $-0.00229$ & $[-0.00248,-0.00199]$ & $1.000$ \\
& Top-depth std. & $-4.42\mathrm{e}{-5}$ & $[-4.37\mathrm{e}{-4},5.27\mathrm{e}{-4}]$ & $0.637$ \\
& Imbalance mean & $-0.03944$ & $[-0.04405,-0.03666]$ & $1.000$ \\
& Imbalance std. & $0.01123$ & $[0.01014,0.01249]$ & $0.000$ \\
\bottomrule
\end{tabular}
\end{table*}

Intervals lie entirely below zero for six LOBench targets and four FI-2010
targets, entirely above zero for two FI-2010 targets, and straddle zero for
top-depth standard deviation on both datasets. These interval counts must not
be combined with the main table's three-of-six result: the main table compares
errors of dataset-level aggregate moments, whereas this bootstrap compares
paired per-window errors and additionally includes terminal mid price.

\subsection{Complete Structural-Validity Results}
\label{app:complete-validity}

Tables~\ref{tab:validity-lobench} and~\ref{tab:validity-fi} report all seven
validity metrics. For compact table headings, let
\(V_s:=V_{\mathrm{spread}}\), \(V_b^q:=V_{\mathrm{bid}}\),
\(V_a^q:=V_{\mathrm{ask}}\),
\(V_b^o:=V_{\mathrm{bid\text{-}ord}}\), and
\(V_a^o:=V_{\mathrm{ask\text{-}ord}}\). With
\(\tau_{\mathrm{bs}}=10^{-4}\) in the evaluated output coordinates, define
the best-spread inconsistency fraction by
\begin{equation}
V_{\mathrm{bs}}
:=
\mathbb E_{i,h}
\left[\mathbf 1\!\left\{e^{\mathrm{bs}}_{i,h}>
\tau_{\mathrm{bs}}\right\}\right].
\label{eq:best-spread-inconsistency}
\end{equation}
Its mean absolute error \(E_{\mathrm{bs}}=E_{\mathrm{best\text{-}spread}}\)
is defined in Appendix~\ref{app:lob-context-action}. Projection removes the first five
violation types, but can leave a small best-spread inconsistency because that
diagnostic compares the reconstructed best spread with the separately decoded
spread channel.

\begin{table*}[t]
\centering
\scriptsize
\caption{Complete LOBench structural-validity results (mean $\pm$ sample
standard deviation over three seeds). All metrics are lower-is-better.}
\label{tab:validity-lobench}
\resizebox{\textwidth}{!}{
\begin{tabular}{lrrrrrrr}
\toprule
Model & $V_s$ & $V_b^q$ & $V_a^q$ & $V_b^o$ & $V_a^o$ & $V_{\mathrm{bs}}$ & $E_{\mathrm{bs}}$ \\
\midrule
Historical continuation sampling & $0$ & $0$ & $.00761\pm.00097$ & $0$ & $.000939\pm.000119$ & $0$ & $0$ \\
Last-state persistence & $0$ & $0$ & $.0137\pm0$ & $0$ & $.00170\pm0$ & $0$ & $0$ \\
Transformer horizon (raw) & $.641\pm.063$ & $.163\pm.042$ & $.127\pm.042$ & $.416\pm.026$ & $.415\pm.026$ & $.997\pm.001$ & $.0176\pm.0051$ \\
Transformer horizon (projected) & $0$ & $0$ & $0$ & $0$ & $0$ & $.448\pm.160$ & $.00281\pm.00130$ \\
Causal AR (raw) & $.100\pm.078$ & $.660\pm.094$ & $.256\pm.121$ & $.485\pm.073$ & $.461\pm.044$ & $.998\pm.001$ & $.0561\pm.0329$ \\
Causal AR (projected) & $0$ & $0$ & $0$ & $0$ & $0$ & $.125\pm.106$ & $.00190\pm.00245$ \\
Diffusion Transformer (raw) & $.589\pm.227$ & $.288\pm.094$ & $.370\pm.117$ & $.486\pm.017$ & $.487\pm.014$ & $.999\pm.000$ & $.106\pm.0067$ \\
Diffusion Transformer (projected) & $0$ & $0$ & $0$ & $0$ & $0$ & $.0392\pm.0144$ & $.00138\pm.00033$ \\
Matched joint CFM & $0$ & $0$ & $0$ & $0$ & $0$ & $.0464\pm.0288$ & $.00143\pm.00011$ \\
PAR-FM (ours) & $0$ & $0$ & $0$ & $0$ & $0$ & $0$ & $0$ \\
\bottomrule
\end{tabular}
}
\end{table*}

\begin{table*}[t]
\centering
\scriptsize
\caption{Complete FI-2010 structural-validity results (mean $\pm$ sample
standard deviation over three seeds). All metrics are lower-is-better.}
\label{tab:validity-fi}
\resizebox{\textwidth}{!}{
\begin{tabular}{lrrrrrrr}
\toprule
Model & $V_s$ & $V_b^q$ & $V_a^q$ & $V_b^o$ & $V_a^o$ & $V_{\mathrm{bs}}$ & $E_{\mathrm{bs}}$ \\
\midrule
Historical continuation sampling & $0$ & $0$ & $0$ & $0$ & $0$ & $0$ & $0$ \\
Last-state persistence & $0$ & $0$ & $0$ & $0$ & $0$ & $0$ & $0$ \\
Transformer horizon (raw) & $0$ & $.0441\pm.0247$ & $.0524\pm.0157$ & $1.40\mathrm{e}{-4}\!\pm\!5.72\mathrm{e}{-5}$ & $1.55\mathrm{e}{-4}\!\pm\!5.55\mathrm{e}{-5}$ & $0$ & $1.41\mathrm{e}{-6}\!\pm\!1.18\mathrm{e}{-7}$ \\
Transformer horizon (projected) & $0$ & $0$ & $0$ & $0$ & $0$ & $0$ & $9.11\mathrm{e}{-7}\!\pm\!4.20\mathrm{e}{-7}$ \\
Causal AR (raw) & $7.14\mathrm{e}{-6}\!\pm\!1.04\mathrm{e}{-5}$ & $.0465\pm.0106$ & $.0387\pm.0098$ & $.00262\pm.00060$ & $.00511\pm.00311$ & $5.64\mathrm{e}{-5}\!\pm\!9.76\mathrm{e}{-5}$ & $1.22\mathrm{e}{-6}\!\pm\!1.38\mathrm{e}{-6}$ \\
Causal AR (projected) & $0$ & $0$ & $0$ & $0$ & $0$ & $3.87\mathrm{e}{-5}\!\pm\!6.71\mathrm{e}{-5}$ & $8.19\mathrm{e}{-7}\!\pm\!8.49\mathrm{e}{-7}$ \\
Diffusion Transformer (raw) & $.00132\pm.00021$ & $.0293\pm.0061$ & $.0457\pm.0138$ & $5.96\mathrm{e}{-4}\!\pm\!1.75\mathrm{e}{-4}$ & $5.23\mathrm{e}{-4}\!\pm\!1.26\mathrm{e}{-4}$ & $3.76\mathrm{e}{-7}\!\pm\!6.51\mathrm{e}{-7}$ & $4.50\mathrm{e}{-6}\!\pm\!4.13\mathrm{e}{-7}$ \\
Diffusion Transformer (projected) & $0$ & $0$ & $0$ & $0$ & $0$ & $0$ & $3.66\mathrm{e}{-6}\!\pm\!2.26\mathrm{e}{-7}$ \\
Matched joint CFM & $0$ & $0$ & $0$ & $0$ & $0$ & $7.52\mathrm{e}{-7}\!\pm\!1.30\mathrm{e}{-6}$ & $2.21\mathrm{e}{-6}\!\pm\!6.29\mathrm{e}{-7}$ \\
PAR-FM (ours) & $0$ & $0$ & $0$ & $0$ & $0$ & $2.12\mathrm{e}{-4}\!\pm\!3.68\mathrm{e}{-4}$ & $1.33\mathrm{e}{-6}\!\pm\!8.46\mathrm{e}{-8}$ \\
\bottomrule
\end{tabular}
}
\end{table*}

\section{Controlled Market-Simulator Audits}
\label{app:market-simulator-audits}

\subsection{ABIDES Paired-Intervention Protocol}
\label{app:abides-audit}

\paragraph{Exact simulator branches.}
We use the ABIDES \texttt{rmsc04} background market at commit
\texttt{f9cbe51342b7}. For each context, the
simulator is advanced once to the intervention time and its complete process
state is forked before any experimental order is submitted. Every action
branch therefore shares the same exchange state, background agents, and
random realization up to the intervention. Histories contain eight snapshots;
futures contain twelve five-second steps. Training uses 400 contexts and five
market-order sizes; validation uses 100 disjoint contexts. The fresh
confirmation set contains 200 further contexts and eleven actions:
\[
\begin{aligned}
\mathcal A_{\mathrm{train}}&=\{-400,-200,0,200,400\},\\
\mathcal A_{\mathrm{test}}&=\{-600,-400,-300,-200,-100,0,\\
&\hspace{22mm}100,200,300,400,600\}.
\end{aligned}
\]
This yields trained-grid, interpolation, and larger-action OOD subsets. The
action-label fractions subsample training contexts; all available nonzero
branches of each selected context remain together. Zero-action futures remain
available for passive pretraining.

\paragraph{Staged comparison and method lock.}
Both methods first learn the passive continuation and then receive the same
fraction of paired action labels. The staged joint model has 262,087
parameters and staged PAR-FM has 263,266, a 0.45\% gap. A validation-only
sweep compares paired-loss weights \(\{0.25,0.5,1,2\}\), passive freezing
versus finetuning for PAR-FM, and the 5\% and 10\% fractions over development
seeds \(\{7,11,23\}\). It selects paired weight 1 with finetuning for the
joint model and paired weight 2 with finetuning for PAR-FM. The complete
selection is frozen in method lock \texttt{59f920bb6d10} before the
confirmation test is generated. The locked confirmation uses five
seeds \(\{7,11,23,37,53\}\), 16 rollout-noise samples, and 24 ODE steps. The
confirmation-set digest begins \texttt{3402720a8881}; complete digests and
machine-readable result locations are recorded in the accompanying artifact.

\paragraph{Metric and inference.}
For each confirmation context, the primary endpoint averages absolute error
between predicted and exact normalized action-effect trajectories over all
nonzero actions, twelve forecast steps, and state dimensions. Context errors
are averaged to one value per seed; the table reports the equal-seed mean and
sample standard deviation. The 5,000-replicate paired percentile procedure
first resamples the five seeds and then paired context errors within each
selected seed. The full-label subgroup intervals in
Table~\ref{tab:abides-subgroups} all include zero. With no prespecified
equivalence margin, they establish neither subgroup superiority nor
equivalence. The larger-action point estimate is therefore only descriptive.

\begin{table}[t]
\centering
\small
\caption{Full-label ABIDES paired differences by action subset. Positive
values favor staged joint CFM; negative values favor staged PAR-FM.}
\label{tab:abides-subgroups}
\begin{tabular}{lrr}
\toprule
Action subset & $\Delta$ & Paired 95\% CI \\
\midrule
Trained grid  & $0.0066$  & $[-0.0079,0.0231]$ \\
Interpolation & $0.0059$  & $[-0.0040,0.0166]$ \\
Larger-action OOD & $-0.0144$ & $[-0.0455,0.0251]$ \\
All nonzero   & $0.0021$  & $[-0.0135,0.0206]$ \\
\bottomrule
\end{tabular}
\end{table}

This protocol supplies ground truth only relative to the specified ABIDES
agent population and matching engine. It complements, but does not convert,
the constraint-guided responses on public observational books into identified
real-market treatment effects.

\subsection{Frozen-Passive Adaptation Audit}
\label{app:adaptation-audit}

Both staged architectures are first trained on market-order sizes
\(\{-200,0,200\}\). Adaptation introduces the previously unseen sizes
\(\{-600,-400,400,600\}\). We compare adapter-only and full PAR-FM updates
with full and parameter-matched partial joint updates.

The adaptation study uses disjoint ABIDES development contexts: 400/100
contexts for base training/validation and 150/50 for adaptation
training/validation. Context budgets of 8, 32, and 128 are sampled only from
the adaptation training pool. The protocol, model sizes, update masks, and
checkpoint-selection rule are locked before generating the separate
200-context confirmation set. Evaluation uses seeds
\(\{7,11,23,37,53\}\), 16 shared rollout-noise samples, and 24 ODE steps.
Mean action fill fractions over the seven relevant sizes range from 95.6\% to
100\% on the confirmation branches.

The comparison uses parameter-matched checkpoints trained separately for each
architecture rather than one shared passive checkpoint. Total parameter
counts differ by 0.45\%; the trainable counts under adapter-only PAR-FM and
partial joint fine-tuning differ by 2.50\%. Adapter-only PAR-FM freezes the
conditioning encoder, passive center, and passive flow, so its passive drift
is zero by construction. Full and partial updates are selected by the same
held-out endpoint-effect criterion with a passive-error term.

Table~\ref{tab:adaptation-full} reports all four update strategies.

\begin{table*}[t]
\centering
\scriptsize
\caption{Complete frozen-passive adaptation results on the fresh 200-context
ABIDES confirmation set. New-action MAE is mean $\pm$ sample standard
deviation over five seeds (lower is better). The two $\Delta$ columns report
after-minus-before MAE changes; negative values are improvements. Passive
drift is the mean absolute change in the normalized no-action rollout.}
\label{tab:adaptation-full}
\resizebox{\textwidth}{!}{
\begin{tabular}{rllccccc}
\toprule
Contexts & Strategy & New-action MAE $\downarrow$
& $\Delta$ passive MAE $\downarrow$
& Passive drift $\downarrow$
& $\Delta$ old-action MAE $\downarrow$
& Updated params. & Steps to best \\
\midrule
8
& PAR adapter only & $0.4954\pm0.0097$ & $0.0000$ & $\mathbf{0.0000}$ & $-0.0047$ & 50.4\% & 6.2 \\
& PAR full         & $0.5018\pm0.0127$ & $0.0695$ & $0.3860$ & $-0.0017$ & 100\% & 5.4 \\
& Joint full       & $\mathbf{0.4728\pm0.0037}$ & $0.0652$ & $0.3757$ & $-0.0037$ & 100\% & 1.8 \\
& Joint partial    & $0.4737\pm0.0029$ & $0.0229$ & $0.2395$ & $-0.0032$ & 49.4\% & 2.2 \\
\midrule
32
& PAR adapter only & $0.4800\pm0.0040$ & $0.0000$ & $\mathbf{0.0000}$ & $-0.0087$ & 50.4\% & 12.8 \\
& PAR full         & $0.4861\pm0.0086$ & $0.0084$ & $0.3057$ & $-0.0059$ & 100\% & 16.4 \\
& Joint full       & $\mathbf{0.4717\pm0.0026}$ & $0.0715$ & $0.4126$ & $-0.0040$ & 100\% & 2.8 \\
& Joint partial    & $0.4736\pm0.0029$ & $0.0189$ & $0.2725$ & $-0.0031$ & 49.4\% & 4.0 \\
\midrule
128
& PAR adapter only & $0.4788\pm0.0023$ & $0.0000$ & $\mathbf{0.0000}$ & $-0.0103$ & 50.4\% & 16.8 \\
& PAR full         & $0.4845\pm0.0072$ & $0.0002$ & $0.3278$ & $-0.0076$ & 100\% & 43.4 \\
& Joint full       & $\mathbf{0.4707\pm0.0043}$ & $0.0051$ & $0.3236$ & $-0.0050$ & 100\% & 18.2 \\
& Joint partial    & $0.4709\pm0.0013$ & $-0.0085$ & $0.2769$ & $-0.0046$ & 49.4\% & 18.2 \\
\bottomrule
\end{tabular}
}
\end{table*}

Table~\ref{tab:adaptation-bootstrap} reports a 5,000-replicate hierarchical
paired bootstrap over seed and confirmation context. Every entry is
adapter-only PAR-FM minus full joint fine-tuning. Thus, positive new-action
MAE favors joint full. Negative changes in the other columns favor the frozen
adapter.

\begin{table*}[t]
\centering
\small
\caption{Paired bootstrap audit for frozen-passive adaptation. Values are
adapter-only PAR-FM minus full joint fine-tuning, with 95\% percentile
intervals over five seeds and 200 confirmation contexts.}
\label{tab:adaptation-bootstrap}
\resizebox{\textwidth}{!}{
\begin{tabular}{rcccc}
\toprule
Contexts
& New-action MAE
& \(\Delta\) passive MAE
& \(\Delta\) old-action MAE
& Passive drift \\
\midrule
8
& $0.0226\;[0.0143,0.0311]$
& $-0.0652\;[-0.1078,-0.0335]$
& $-0.0010\;[-0.0049,0.0028]$
& $-0.3757\;[-0.4069,-0.3418]$ \\
32
& $0.0083\;[0.0037,0.0128]$
& $-0.0715\;[-0.1013,-0.0415]$
& $-0.0047\;[-0.0092,-0.0006]$
& $-0.4126\;[-0.4827,-0.3434]$ \\
128
& $0.0081\;[0.0050,0.0116]$
& $-0.0051\;[-0.0164,0.0066]$
& $-0.0053\;[-0.0076,-0.0026]$
& $-0.3236\;[-0.3521,-0.2930]$ \\
\bottomrule
\end{tabular}
}
\end{table*}

The new-action intervals exclude zero at every budget in favor of joint full.
The passive-drift intervals exclude zero at every budget in favor of the
adapter-only PAR-FM. Old-action retention favors the adapter at 32 and 128
contexts, while the 8-context interval includes zero; the passive-MAE-change
interval includes zero at 128 contexts. These results support exact
non-interference as the modular benefit, not an action-prediction advantage.

\section{Cross-Domain Portability Experiments}
\label{app:cross-domain-portability}

We conduct two small, separately trained, domain-specific experiments to check
whether the passive--action interface can be instantiated outside LOB data.
The first uses microscopic traffic dynamics in SUMO, and the second uses
action-conditioned visual dynamics in Gymnasium \texttt{Pendulum-v1}. Neither
experiment transfers LOB weights or representations. They reuse only the
decomposition into a passive vector field and an action-dependent residual
field, without the LOB structural parameterization or metric-space
calibration. We compare three models in each domain: a non-responsive
passive-only flow, a direct joint action-conditioned flow, and the proposed
passive--action residual flow. The joint and residual models are matched as
closely as possible in trainable parameter count and are trained on the same
domain-specific data. All results are reported as mean $\pm$ sample standard
deviation over seeds $\{7,11,23\}$.

\subsection{Microscopic Traffic Control under Held-Out Demand}
\label{app:sumo-heldout-demand}

\paragraph{Environment and paired interventions.}
We construct a single signalized intersection in the SUMO microscopic traffic
simulator \cite{alvarezMicroscopicTrafficSimulation2018}, with two north--south
and two east--west incoming approaches. The
state at each observation interval contains queue length, mean speed, and
departures for the two traffic directions. Each example contains eight history
intervals and a twelve-interval prediction horizon, with each interval
representing ten seconds. The scalar action controls the allocation of green
time: positive actions favor north--south traffic and negative actions favor
east--west traffic, while the total signal-cycle length remains fixed.

To obtain paired counterfactuals, we save the complete SUMO microscopic state
immediately before each intervention. We then replay actions from the grid
\[
  \mathcal{A}_{\mathrm{traffic}} = \{-1,-0.5,0,0.5,1\}
\]
using exactly the same vehicle positions, velocities, routes, and arrival
schedule. Thus, differences among futures are caused by the signal intervention
rather than different traffic realizations. The explicit zero action provides
the passive anchor used by the residual model.

\paragraph{Demand shift.}
Training and validation contexts use demands of 600--850
vehicles/hour/approach. In addition to an in-domain test split, we evaluate on
disjoint low-demand (300--450) and high-demand (1000--1150) ranges. This
setting evaluates the separately trained traffic model on demand ranges not
observed during training, rather than only interpolating among training
contexts.

\begin{figure}[t]
  \centering
  \includegraphics[width=0.95\linewidth]{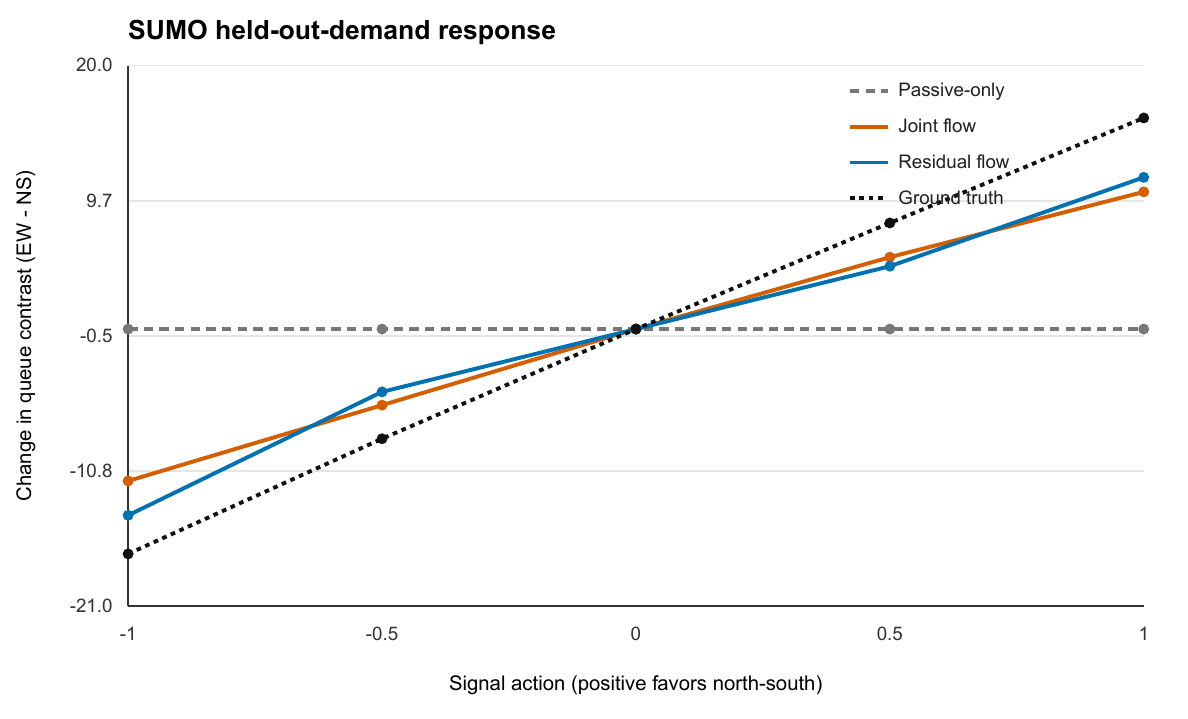}
  \caption{Paired traffic response under held-out SUMO demand. Every action is
  replayed from the same saved microscopic state. Positive actions allocate
  more green time to north--south traffic.}
  \Description{Line chart of the change in east--west minus north--south queue
  length against signal actions from -1 to 1. The ground-truth, joint-flow, and
  residual-flow curves rise monotonically and cross near zero action, while the
  passive-only curve remains approximately flat near zero response.}
  \label{fig:sumo-response}
\end{figure}

\paragraph{Results.}
Table~\ref{tab:sumo-demand-shift} reports the three-seed results. On the
combined held-out demand ranges, the passive--action residual flow obtains
normalized RMSE $0.821\pm0.041$ and response MAE $4.597\pm0.697$, compared
with $0.841\pm0.030$ and $4.926\pm1.275$ for the capacity-matched joint flow.
The passive-only model is
non-responsive and has response MAE 12.340. The residual model recovers the
correct intervention direction with accuracy $0.986\pm0.011$ and achieves
strict per-context monotonicity $0.958\pm0.044$. Figure~\ref{fig:sumo-response}
shows that its predicted queue response follows the ground-truth ordering over
the action grid.

The residual model has similar trajectory and response point estimates to
joint conditioning, but it does not dominate every downstream metric. In
particular, its policy regret is $3.229\pm2.394$, compared with
$0.490\pm0.235$ for the joint model. We therefore interpret the SUMO result as
a domain-specific usability check under demand shift, not as evidence of
cross-domain transfer or superior traffic control.

\begin{table*}[!t]
\centering
\scriptsize
\setlength{\tabcolsep}{3pt}
\resizebox{\textwidth}{!}{%
\begin{tabular}{lrrrrrrr}
\toprule
Model & In RMSE $\downarrow$ & Low RMSE $\downarrow$ & High RMSE $\downarrow$ & Held-out response MAE $\downarrow$ & Direction $\uparrow$ & Monotonic $\uparrow$ & Policy regret $\downarrow$ \\
\midrule
Passive-only flow & 0.907 $\pm$ 0.008 & 0.676 $\pm$ 0.063 & 1.445 $\pm$ 0.094 & 12.340 $\pm$ 0.000 & 0.000 $\pm$ 0.000 & 0.000 $\pm$ 0.000 & 9.580 $\pm$ 0.000 \\
Joint action-conditioned flow & 0.446 $\pm$ 0.025 & 0.520 $\pm$ 0.013 & 1.070 $\pm$ 0.039 & 4.926 $\pm$ 1.275 & 0.997 $\pm$ 0.000 & 1.000 $\pm$ 0.000 & 0.490 $\pm$ 0.235 \\
Passive-action residual flow & 0.442 $\pm$ 0.012 & 0.539 $\pm$ 0.084 & 1.024 $\pm$ 0.093 & 4.597 $\pm$ 0.697 & 0.986 $\pm$ 0.011 & 0.958 $\pm$ 0.044 & 3.229 $\pm$ 2.394 \\
\bottomrule
\end{tabular}
}
\caption{Held-out-demand results using Eclipse SUMO 1.27.1, reported as mean
$\pm$ sample standard deviation over three seeds. Training demand is 600--850
veh/h/approach; low- and high-demand evaluation ranges are 300--450 and
1000--1150 veh/h/approach, respectively. All counterfactual actions are
replayed from the same saved SUMO microscopic state.}
\label{tab:sumo-demand-shift}
\end{table*}

\begin{table*}[t]
\centering
\scriptsize
\setlength{\tabcolsep}{3pt}
\resizebox{\textwidth}{!}{%
\begin{tabular}{lrrrrrrr}
\toprule
Model
& Params
& Pixel RMSE $\downarrow$
& \shortstack{Pose error\\(deg) $\downarrow$}
& \shortstack{Pixel response MAE\\$\times 10^3$ $\downarrow$}
& \shortstack{Response\\cosine $\uparrow$}
& \shortstack{Pose response MAE\\(deg) $\downarrow$}
& Direction $\uparrow$ \\
\midrule
Passive-only flow & 202,562 & 0.092 $\pm$ 0.001 & 16.85 $\pm$ 0.53 & 18.43 $\pm$ 0.00 & 0.000 $\pm$ 0.000 & 29.52 $\pm$ 0.00 & 0.000 $\pm$ 0.000 \\
Joint action-conditioned flow & 206,850 & 0.068 $\pm$ 0.001 & 7.34 $\pm$ 0.33 & 17.00 $\pm$ 0.56 & 0.526 $\pm$ 0.036 & 4.95 $\pm$ 0.44 & 1.000 $\pm$ 0.000 \\
Passive-action residual flow & 210,192 & 0.069 $\pm$ 0.003 & 7.96 $\pm$ 0.48 & 17.13 $\pm$ 0.66 & 0.493 $\pm$ 0.031 & 5.66 $\pm$ 0.88 & 1.000 $\pm$ 0.000 \\
\bottomrule
\end{tabular}
}
\caption{Held-out initial-state results for the Gymnasium
\texttt{Pendulum-v1} RGB visual-dynamics experiment, reported as mean $\pm$
sample standard deviation over three training seeds. The flow operates on fixed
two-dimensional visual pose latents and is evaluated after fixed rendering.
All torque counterfactuals are replayed from the same saved simulator state;
response metrics are computed relative to the paired zero-torque future.}
\label{tab:video-portability}
\end{table*}

\begin{figure*}[t]
  \centering
  \begin{minipage}[t]{0.5\textwidth}
    \centering
    \includegraphics[width=\linewidth]{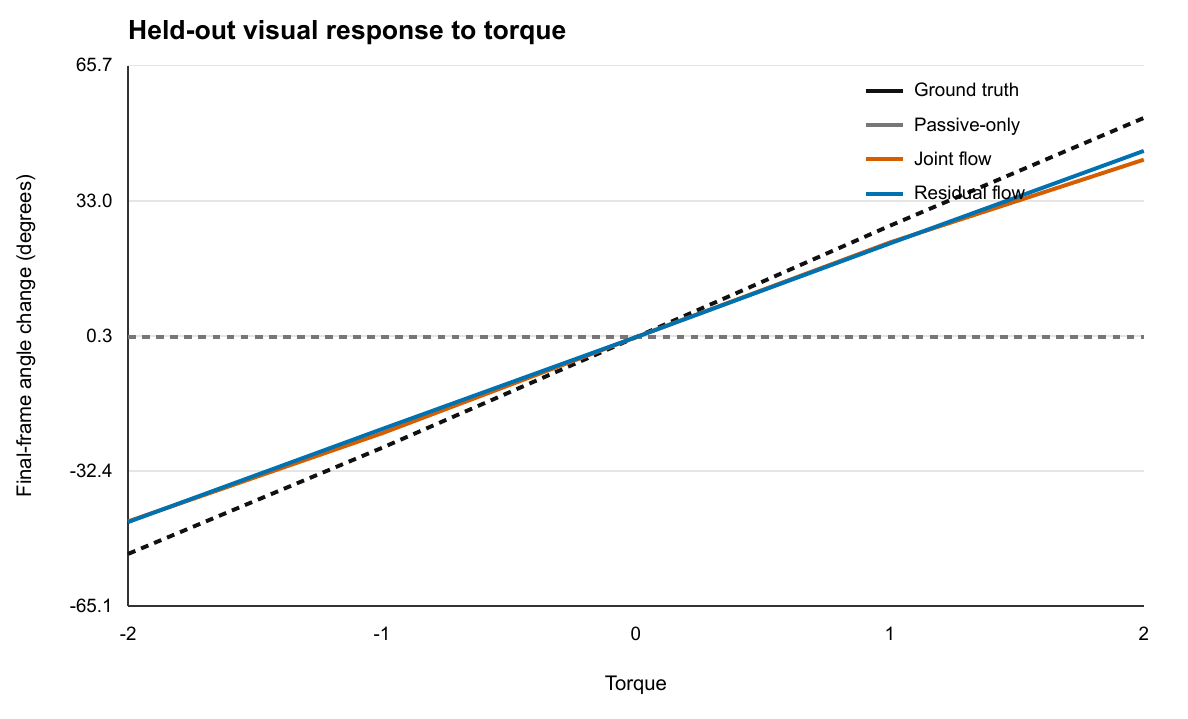}
  \end{minipage}
  \hfill
  \begin{minipage}[t]{0.30\textwidth}
    \centering
    \includegraphics[width=\linewidth]{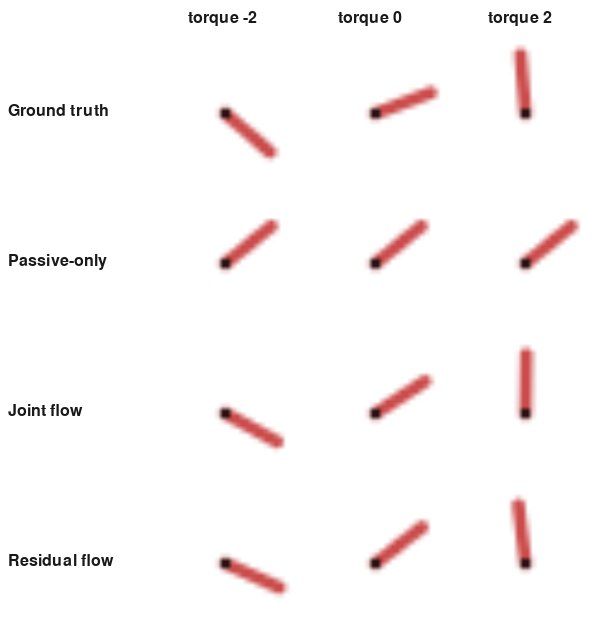}
  \end{minipage}
  \caption{Action-conditioned Pendulum visual dynamics. Left: mean final-frame
  pose response relative to zero torque. Right: representative held-out
  futures for negative, zero, and positive torque. The passive model cannot
  respond to torque, while both action-conditioned models recover the correct
  direction.}
  \Description{Two-panel comparison of Pendulum responses. The left panel plots
  final-frame angle change against torque from -2 to 2: ground truth, joint
  flow, and residual flow increase monotonically, whereas passive-only remains
  flat near zero. The right panel is a grid of pendulum frames for torques -2,
  0, and 2, comparing ground truth, passive-only, joint-flow, and residual-flow
  futures; the action-conditioned models change orientation with torque while
  passive-only produces nearly unchanged orientations.}
  \label{fig:pendulum-response}
\end{figure*}

\subsection{Action-Conditioned Visual Dynamics}
\label{app:pendulum-video}

\paragraph{Visual representation and paired futures.}
We use rendered RGB frames from Gymnasium \texttt{Pendulum-v1}
\cite{towersGymnasiumStandardInterface2024}, where the control input is a
continuous torque. Each frame is center-cropped and resized
to $32\times32$ pixels. A fixed color-centroid encoder maps the red pendulum in
each RGB frame to the two-dimensional visual pose latent
$(\cos\theta,\sin\theta)$. The flow observes four latent history frames and a
scalar torque; simulator angle and angular velocity are never supplied to the
model. A fixed renderer maps predicted pose latents back to RGB frames for
pixel-space evaluation and qualitative visualization.

We generate 120 training, 30 validation, and 50 held-out test initial states.
For each history, we save the terminal simulator state and replay six-frame
futures under the torque grid
\[
  \mathcal{A}_{\mathrm{video}} = \{-2,-1,0,1,2\}.
\]
All torque counterfactuals therefore start from the same pendulum state, and
zero torque is an explicit no-action anchor. Test initial states are disjoint
from training and validation states.

\paragraph{Results.}
Table~\ref{tab:video-portability} summarizes the three-seed results. The
passive--action residual flow obtains pixel RMSE $0.069\pm0.003$, pose error
$7.96\pm0.48$ degrees, and paired pose-response MAE $5.66\pm0.88$ degrees. It
recovers the correct torque-response direction with accuracy
$1.000\pm0.000$. By contrast, the passive-only flow produces identical
counterfactual predictions for all torques, giving direction accuracy zero
and pose-response MAE 29.52 degrees. The capacity-matched joint flow is
slightly stronger in pose error ($7.34\pm0.33$ degrees) and response cosine
($0.526\pm0.036$ versus $0.493\pm0.031$), while both responsive models recover
the correct action direction. Figure~\ref{fig:pendulum-response} shows the
torque-response curve and representative decoded futures.

This experiment isolates controlled visual dynamics rather than perception:
the visual encoder is fixed and the generative model operates in a compact
pose-latent space. Accordingly, it should not be interpreted as an end-to-end
or state-of-the-art video prediction result. It instead provides a transparent
test that the no-action anchor and action-residual construction remain usable
for a visually observed dynamical system.

\subsection*{Interpretation}
Together, the two separately trained studies show that the interface can be
implemented in two controlled domains with different state representations.
They do not test zero-shot transfer, broad cross-domain generalization,
end-to-end video representation learning, or universal superiority over direct
joint conditioning. We therefore treat them as appendix-level portability
checks and restrict the main empirical claims to the stated LOB protocols.

\end{document}